\documentclass[11pt]{article}

\usepackage[preprint]{acl}

\usepackage{times}
\usepackage{latexsym}

\usepackage[T1]{fontenc}

\usepackage[utf8]{inputenc}

\usepackage{microtype}

\usepackage{inconsolata}

\usepackage{graphicx}

\usepackage{amsmath}
\usepackage{amssymb}
\usepackage{amsthm}
\usepackage{booktabs}
\usepackage{multirow}
\usepackage{colortbl}
\definecolor{oursbg}{HTML}{E6EEF6}
\newtheorem{proposition}{Proposition}
\usepackage{tcolorbox}
\definecolor{propframe}{HTML}{4A6FA5}
\newtcolorbox{propbox}{colback=oursbg, colframe=propframe, boxrule=0.6pt, arc=1.5pt,
  left=4pt, right=4pt, top=1pt, bottom=3pt, before skip=6pt, after skip=6pt}
\usepackage{algorithm}
\usepackage{algpseudocode}
\usepackage{array}
\usepackage{enumitem}

\newcommand{\method}{\textsc{Coal}}

\definecolor{coalname1}{HTML}{3D3D4A}
\definecolor{coalname2}{HTML}{A33A16}
\definecolor{coalname3}{HTML}{E0531B}
\definecolor{coalname4}{HTML}{F2930C}
\newcommand{\methodlogo}{\raisebox{-0.3\height}{\includegraphics[height=1.7em]{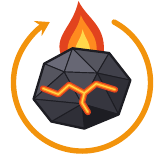}}}
\newcommand{\methodtitle}{\textsc{\textcolor{coalname1}{C}\textcolor{coalname2}{o}\textcolor{coalname3}{a}\textcolor{coalname4}{l}}}

\newcommand{\codeurl}{https://github.com/CodeFernVoyager/COAL}

\title{\methodlogo\hspace{0.3em}\methodtitle: Cache Once, Adapt Loops\\in Looped Diffusion Language Models}

\author{
  \textbf{Qi Lu\textsuperscript{1,2$\ast$},}
  \textbf{Wenrui Zhu\textsuperscript{3$\ast$},}
  \textbf{Yiran Zhu\textsuperscript{4$\ast$},}
  \textbf{Zilin Li\textsuperscript{5},}
  \textbf{Xuran Wang\textsuperscript{6},}
\\
  \textbf{Chuhan Song\textsuperscript{7},}
  \textbf{Yucheng Zhao\textsuperscript{3},}
  \textbf{Wei Yang\textsuperscript{4},}
  \textbf{Wencheng Ye\textsuperscript{8,9},}
  \textbf{Yinqiao Lu\textsuperscript{1},}
\\
  \textbf{Xiaopeng Tan\textsuperscript{10},}
  \textbf{David Yuanda Gan\textsuperscript{11},}
  \textbf{Zitao Su\textsuperscript{12},}
  \textbf{Yuhua Jiang\textsuperscript{1$\dagger$}}
\\
\\
  \textsuperscript{1}Tsinghua University,
  \textsuperscript{2}The Chinese University of Hong Kong,
\\
  \textsuperscript{3}Huazhong University of Science and Technology,
\\
  \textsuperscript{4}University of Science and Technology of China,
  \textsuperscript{5}The Hong Kong Polytechnic University,
\\
  \textsuperscript{6}Institute of Software, Chinese Academy of Sciences,
  \textsuperscript{7}University of Oxford,
\\
  \textsuperscript{8}Tongji University,
  \textsuperscript{9}Shanghai Jiao Tong University,
  \textsuperscript{10}Institut d'Optique Graduate School,
\\
  \textsuperscript{11}Peking University,
  \textsuperscript{12}Renmin University of China
}

\begin{document}

\makeatletter
\g@addto@macro\@maketitle{%
  \vspace{-0.3in}%
  \noindent\begin{minipage}{\textwidth}
    \centering
    \includegraphics[width=0.92\textwidth]{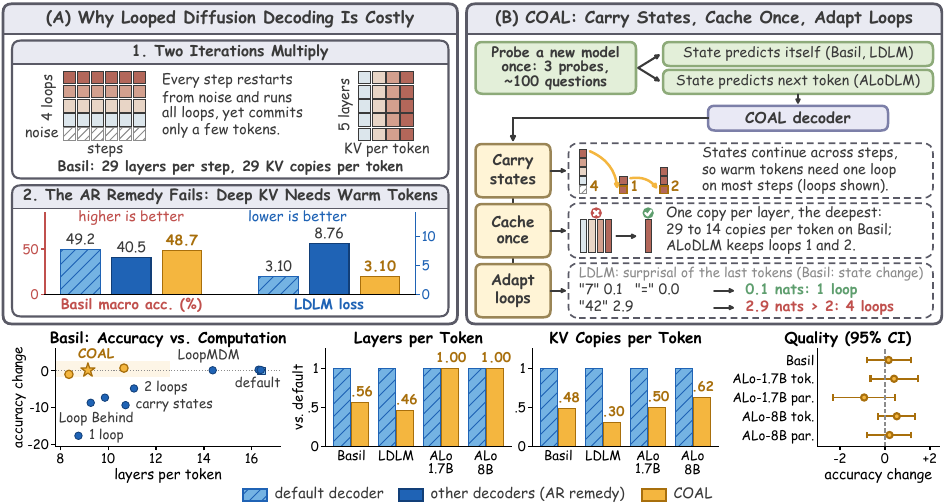}
    \def\@captype{figure}%
    \caption{\textbf{(A)} Why decoding is costly and the AR remedy fails. \textbf{(B)} The three parts of \method{}. \textbf{Bottom:} vs.\ the default decoder (ALo: ALoDLM; tok./par.: its modes). \textbf{\emph{Among the methods in Table~\ref{tab:basil}, \method{} uses 56\% of the default layers on Basil at $+0.2$ points (95\% CI $-0.8$ to $+1.2$).}}}
    \label{fig:teaser}
  \end{minipage}
  \vspace{6pt}%
}
\makeatother

\maketitle
\begingroup
\renewcommand{\thefootnote}{\fnsymbol{footnote}}
\footnotetext[1]{Equal contribution.}
\footnotetext[2]{Corresponding author.}
\endgroup
\begin{abstract}
Looped diffusion language models run a shared block of layers for several loops within each denoising step.
Their default decoder restarts the loops at every step and keeps a cache for every loop, although consecutive steps differ by only a few tokens.
We find that the remedy of autoregressive looped models, fewer loops reading the deepest cache, fails here: tokens restarted from noise gain much less from that cache than tokens continuing from the previous step, and may even be harmed.
We therefore propose \method{} (\textbf{C}ache \textbf{O}nce, \textbf{A}dapt \textbf{L}oops), a training-free decoder that carries loop states across steps, keeps one cache copy per layer, and adds loops only when the states have not settled, judged by their change or by the surprisal of newly committed tokens.
For models converted from autoregressive ones, whose committed tokens encode the next token, \method{} instead caches the first two loops without carrying states.
A short probe of three model properties configures \method{} for a new model.
Across the evaluated Basil and ALoDLM settings on mathematical reasoning and code generation, pooled accuracy differences range from $-0.9$ to $+0.5$ points; on language modeling with LDLM, per-token loss changes by at most 0.003. \method{} reduces sequential layers on both block-wise families and KV storage on all three.
Code is available at \expandafter\url\expandafter{\codeurl}.
\end{abstract}

\clearpage
\section{Introduction}
\label{sec:intro}

Looped language models apply one block of layers several times, adding depth without adding parameters \citep{dehghani2019universal,geiping2025huginn}.
Recent diffusion language models, namely LoopMDM \citep{lee2026loopmdm}, ALoDLM \citep{fang2026alodlm}, Basil \citep{miele2026basil}, and LDLM \citep{angelis2026restart}, apply a shared block several times within each denoising step; we call each application a \emph{loop}.
Their decoding is expensive because two nested iterations multiply: a block is completed over many denoising steps, and the default decoder starts every step from noise and runs all loops.
Since a token at loop $r$ attends to the loop-$r$ keys and values of earlier tokens, the decoder also keeps a key--value (KV) copy for every loop.
Both computation and memory thus grow with the number of loops, although consecutive steps commit only a few new tokens and most of each step repeats the previous one.

Autoregressive looped models suggest a remedy: the token being written runs fewer loops and reads the deepest cache, which earlier tokens already computed \citep{gong2026loopbehind,jin2026late}.
We find that it fails in diffusion language models (Figure~\ref{fig:teaser}A), lowering accuracy by 8.7 points on Basil and nearly tripling the per-token loss on LDLM.
The cause is the state of the reader.
A token that restarts from noise is \emph{cold}: one loop is too few for it even with the deep cache, which on LDLM actually hurts it.
A token that continues its state from the previous step is \emph{warm}, and one loop over the deep cache nearly suffices (\S\ref{sec:motivation}).

Diffusion decoding offers a way out: every denoising step recomputes the same positions, so successive steps can serve as additional loops.
We propose \method{} (\textbf{C}ache \textbf{O}nce, \textbf{A}dapt \textbf{L}oops), a training-free decoder that carries loop states across steps, keeps one KV copy per layer, and runs one loop per step unless the states have not settled.
In models converted from autoregressive ones, however, a written token's state predicts the next token rather than itself, so deep caches mislead later tokens; for these models \method{} caches the first two loops and restarts states.
Three short probes tell which setting a new model needs.

We evaluate \method{} on Basil~1B, LDLM~1.3B, and ALoDLM~1.7B and 8B, with mathematical reasoning (GSM8K, \citealp{cobbe2021gsm8k}; MATH-500, \citealp{hendrycks2021math,lightman2024verify}), code generation (MBPP, \citealp{austin2021mbpp}; HumanEval, \citealp{chen2021humaneval}), and language modeling (WikiText-103, \citealp{merity2017wikitext}).
\method{} achieves average quality comparable to the default decoder on all four models while reducing sequential layers per token by 44\% on Basil and by 43\% to 54\% on LDLM and storing 38\% to 70\% fewer KV copies.
On Basil, every existing method that cuts computation to 0.61 times the default or less loses at least seven accuracy points.
Our contributions are:
\begin{itemize}[leftmargin=*, topsep=2pt, itemsep=1pt, parsep=0pt]
  \item \textbf{Diagnosis.} Reading one deep cache with few loops fails in looped diffusion models because a deep cache needs warm readers; carrying states across steps provides them.
  \item \textbf{Method.} \method{}, a training-free decoder that carries states, caches once, and adapts its loops with a surprisal criterion backed by an information-theoretic bound, plus three probes that configure it for new models.
  \item \looseness=-1 \textbf{Evaluation.} On four models, three families, and five benchmarks, \method{} maintains comparable quality, cuts computation on block-wise models and memory on all; among the compared methods, only it reaches low computation at comparable accuracy.
\end{itemize}

\section{Related Work}
\label{sec:related}

\paragraph{Looped models.}
Universal Transformers share layers across depth \citep{dehghani2019universal}; adaptive computation time (ACT) halts once enough computation has been spent \citep{graves2016act}; and recurrent-depth models scale test-time computation through iteration \citep{geiping2025huginn}.
Among looped diffusion models, LoopMDM stops looping when the states change little \citep{lee2026loopmdm}, and ALoDLM loops adaptively within a sliding window \citep{fang2026alodlm}.
Don't Restart the Loop \citep{angelis2026restart} and CoFRe \citep{miele2026cofre} carry loop states across steps but use no KV cache.
We show that carried states make a single deep cache usable, and identify the models whose states should not be carried.

\paragraph{Caches for looped and diffusion models.}
\looseness=-1
In looped autoregressive models, Loop Behind \citep{gong2026loopbehind} and Late Entry \citep{jin2026late} let the token being written run fewer loops and read deeper caches.
Other methods keep fewer copies \citep{schwethelm2026cdb,zhang2026sinkloop,geiping2025samplers,prairie2026benice} or compress them \citep{zhou2026loopkv,cheong2026loopvq,oneill2026lla}.
In these models, each token is computed only once and is therefore always cold.
Caching methods for diffusion models fall into several groups: caching finished blocks \citep{arriola2025block,wu2025fastdllm}, delaying caching \citep{ma2025dkv}, starting to decode later blocks early \citep{wang2025d2f}, and refreshing the cache according to the entropy of decoded tokens \citep{cheong2026entropycache}.
All of them assume a single forward pass per denoising step and do not account for multiple loops within a step.
When we transfer two representative schemes, block-level caching and delayed caching, to a looped diffusion model (Basil), accuracy drops by 1.0 to 7.3 points (Appendix~\ref{app:ported}).
Appendix~\ref{app:related} discusses these methods in more detail.

\section{Background}
\label{sec:background}

\subsection{Looped Diffusion Language Models}

Masked diffusion language models generate text by gradually unmasking it \citep{sahoo2024mdlm,lou2024sedd,nie2025llada}.
Block-wise variants write a block of $B=32$ positions at a time \citep{arriola2025block}.
A block is completed over several denoising steps; each step predicts every masked position and commits the confident ones.
Earlier blocks are fixed and visible through a KV cache, and later blocks are not.

A looped model divides its layers into a prelude $P$, a shared block $F$, and a coda $Q$.
At denoising step $t$, the prelude encodes the current block, $e_t = P(x_t)$, and the shared block refines a loop state $h$ for every position of the block.
Starting from noise, $h^{(0)}_t \sim \mathcal{N}(0, I)$, the default decoder computes
\begin{equation}
  h^{(r)}_t = F\big(h^{(r-1)}_t,\, e_t;\, \mathcal{C}^{(r)}\big), \quad r = 1, \dots, R,
  \label{eq:default}
\end{equation}
after which the coda maps $h^{(R)}_t$ to token distributions.
Here $\mathcal{C}^{(r)}$ holds the keys and values that earlier blocks produced at loop $r$.
Basil uses two prelude layers, five shared layers with $R=4$, and seven coda layers \citep{miele2026basil}; LDLM uses $R=8$ \citep{angelis2026restart}.
ALoDLM replaces blocks by a window that slides to the right and writes tokens at every loop, either one token per loop (token-by-token mode) or every confident token (parallel mode) \citep{fang2026alodlm}.

\subsection{Cost of the Default Decoder}
\label{sec:cost}

Let the prelude and the coda together have $n_o$ layers and the shared block $n_r$ layers, and let a block of $B$ positions be completed in $T$ denoising steps.
The default decoder pays three costs.
First, every step restarts Equation~\ref{eq:default} from noise and evaluates $n_o + R\,n_r$ layers one after another, although it commits only $B/T$ tokens on average.
Second, a token at loop $r$ reads $\mathcal{C}^{(r)}$, so each shared layer caches $R$ copies of the keys and values of every earlier token, and each other layer caches one.
Third, a completed block receives one more full pass of $n_o + R\,n_r$ layers that computes its final keys and values.
We measure decoding work by \emph{layers per token} $N_{\text{layer}}$, the number of layers evaluated sequentially per generated token, excluding prompt processing, and KV storage by \emph{KV copies per token} $N_{\text{KV}}$, the number of cached key--value pairs per token across layers.
For the default decoder,
\begin{equation}
  \begin{aligned}
    N_{\text{layer}} &= \frac{(T+1)\,(n_o + R\,n_r)}{B}, \\[2pt]
    N_{\text{KV}} &= n_o + R\,n_r.
  \end{aligned}
  \label{eq:cost}
\end{equation}
Both grow linearly with $R$: the loops that add depth multiply the work of every step and the size of the cache alike.
We measure latency and throughput separately on an A100 (Appendix~\ref{app:speed}).
Appendix~\ref{app:cost} extends Equation~\ref{eq:cost} to decoders that vary the number of loops per step.

\section{\method{}}
\label{sec:method}

\begin{figure*}[t]
  \centering
  \includegraphics[width=\textwidth]{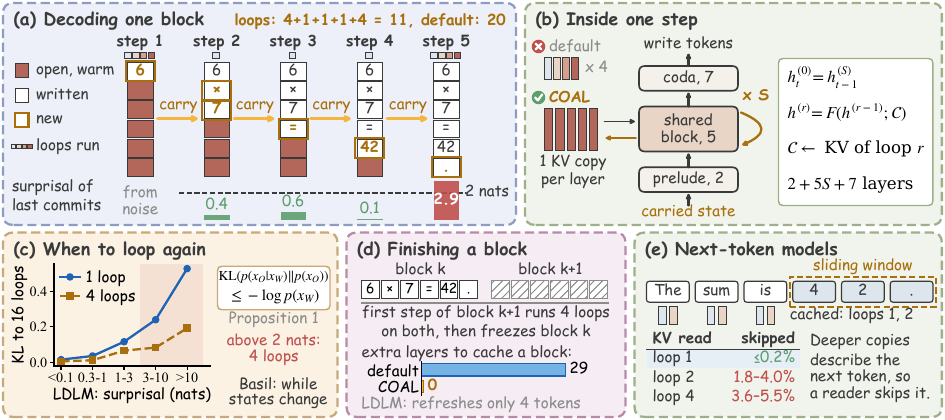}
  \caption{\textbf{The mechanism of \method{}.} \textbf{(a)} After the first step, states are carried and one loop runs unless the last commitment was surprising. \textbf{(b)} Inside a step (Basil), each layer keeps one KV copy, overwritten by every loop. \textbf{(c)} The surprisal of the last commitments bounds the change they cause (Proposition~\ref{prop:surprisal}). \textbf{(d)} A finished block is refreshed within the next block's first step. \textbf{(e)} Next-token models cache loops 1 and 2. \textbf{\emph{Most steps run one loop, and the cache holds one or two copies per layer.}}}
  \label{fig:pipeline}
\end{figure*}

\method{} changes only the decoder.
We first present the two observations that shape it (\S\ref{sec:motivation}), then describe one decoding step (\S\ref{sec:decoding}; Figure~\ref{fig:pipeline}) and the configuration of a new model (\S\ref{sec:configure}).

\begin{figure}[t]
  \centering
  \includegraphics[width=\columnwidth]{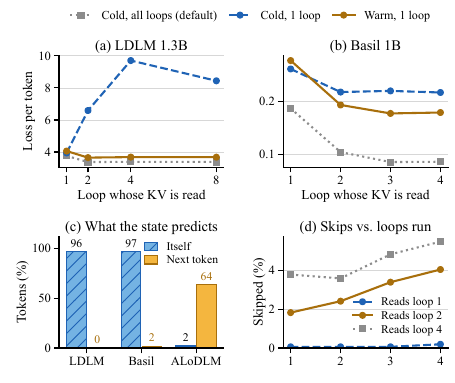}
  \caption{\looseness=-1 \textbf{(a, b)} Loss of a one-loop reader by the loop whose KV it reads. \textbf{(c)} What a written token's state predicts. \textbf{(d)} ALoDLM 1.7B skips. \textbf{\emph{Deep caches need warm readers and mislead next-token models.}}}
  \label{fig:analysis}
\end{figure}

\subsection{Motivation: Two Observations}
\label{sec:motivation}

\paragraph{Deep caches need warm readers.}
The autoregressive remedy assumes that a token can borrow depth from the cache: if earlier tokens have run all loops, a token that runs one loop may still read their deepest keys and values.
We test this assumption on fixed answers, letting the token being written run one loop per step and read the cache of earlier blocks from a chosen loop.
Figure~\ref{fig:analysis}a--b shows that the assumption holds only for warm readers.
On LDLM, the loss of a cold reader rises from 3.95 when it reads loop~1 to 8.44 when it reads loop~8, the deepest, whereas the loss of a warm reader falls from 4.06 to 3.68, close to the 3.38 of the full default decoder.
On Basil, reading the deepest loop lowers the loss of a cold reader by 0.044 and that of a warm reader by 0.097.
The difference follows from how diffusion models decode.
In an autoregressive model, each token is computed once and is always cold.
In a diffusion model, the same positions are recomputed at every step, so a carried state accumulates loops across steps and reaches the depth of the cached keys and values.

\paragraph{Some written tokens encode their successor.}
A deep cache is useful only if its keys and values describe the tokens they belong to.
We apply the output layer to the state of each written token and record whether its most likely prediction is the token itself or the next token (Figure~\ref{fig:analysis}c).
In LDLM and Basil, 96\% and 97\% of written tokens predict themselves.
In ALoDLM, only 2\% do, and 64\% predict the next token, because the model was converted from an autoregressive language model trained to predict the next token at every loop.
For such a model, a token being written that reads deep keys and values may conclude that the next token is already present and skip it.
Reading loop~1 of earlier tokens causes at most 0.2\% skips, whereas reading loop~2 causes 1.8\% to 4.0\% and reading loop~4 causes 3.6\% to 5.5\% (Figure~\ref{fig:analysis}d).
Carrying states also harms ALoDLM: in token-by-token mode, its accuracy drops by 9.7 points at 1.7B and 20.7 points at 8B (Table~\ref{tab:other}).
Models of this kind therefore need a shallow cache and fresh states.

\subsection{Decoding with \method{}}
\label{sec:decoding}

\paragraph{Carrying loop states.}
The first step of each block starts from noise and runs all $R$ loops, as in the default decoder.
At every later step, the loop state continues from the end of the previous step, $h^{(0)}_t = h^{(S_{t-1})}_{t-1}$, where $S_{t-1}$ is the number of loops run at step $t-1$.
Positions committed at step $t-1$ require a separate rule, because their state still encodes the prediction made before the commitment.
By default they restart from noise, so that an outdated prediction does not mislead other positions; in models whose cold tokens fail to read the deep cache (Figure~\ref{fig:analysis}a), they continue instead, and a probe decides between the two (\S\ref{sec:configure}).
Figure~\ref{fig:pipeline}a follows one block through these steps.

\paragraph{Caching once.}
Each shared layer keeps a single KV copy per token, which every loop overwrites, so the cache holds the deepest loop, which warm readers can use effectively.
For models whose written tokens predict the next token, tokens that leave the window keep the keys and values of the first two loops; a token in its first loop reads the first copy, and later loops read the second.
Such models keep their default decoding schedule, and their prompt needs only two loops instead of $R$ (Figure~\ref{fig:pipeline}e).
With $c$ copies per shared layer ($c = 1$, or 2 for next-token models), $N_{\text{KV}}$ falls from $n_o + R\,n_r$ to $n_o + c\,n_r$ (Appendix~\ref{app:cost}).

\paragraph{Adapting the number of loops.}
\looseness=-1
Because the state is carried, a step only needs to absorb the tokens committed in the previous step.
\method{} therefore runs one loop and adds loops, up to a cap $S_{\max}$, only when the states have not settled.
Each model uses one of two signals.
The first, adapted from LoopMDM \citep{lee2026loopmdm}, measures the relative change of the states, averaged over the open positions; another loop runs while $\lVert h^{(r)} - h^{(r-1)} \rVert / \lVert h^{(r)} \rVert > \epsilon$.
The second considers the tokens $x_W$ committed in the previous step and runs $S_{\max}$ loops if their surprisal $-\log p(x_W)$, computed as $-\sum_{i \in W} \log p(x_i)$ from the per-position predictions, exceeds a threshold $\tau$, and one loop otherwise.
The surprisal is known when the tokens are written and bounds how far their commitment can move the predictions at the positions that remain open:
\begin{propbox}
\begin{proposition}[Surprisal bounds the change of a commitment]
Let $p$ be any joint distribution over the tokens $x = (x_1, \dots, x_B) \in \mathcal{V}^B$ of a block, where $\mathcal{V}$ is the vocabulary.
Let $W \subseteq [B] = \{1, \dots, B\}$ be the positions committed in a step, with values $x_W$ such that $p(x_W) > 0$, and let $O \subseteq [B] \setminus W$ be positions that remain open.
Then
\[
  \mathrm{KL}\big(p(x_O \mid x_W) \,\Vert\, p(x_O)\big) \le -\log p(x_W),
\]
where $p(x_O)$ is the marginal on $O$, $p(x_O \mid x_W)$ the conditional given $x_W$, $\mathrm{KL}(q \,\Vert\, r) = \sum_{x_O} q(x_O) \log \frac{q(x_O)}{r(x_O)}$, with natural logarithms.
\label{prop:surprisal}
\end{proposition}
\end{propbox}
\noindent The two distributions are the predictions at the open positions before and after the commitment, so the left side measures how far the commitment moves them.
Appendix~\ref{app:theory} gives the proof, and Figure~\ref{fig:pipeline}c shows the predicted trend.
Low joint surprisal guarantees a small KL divergence at the remaining positions, whereas high surprisal allows a larger change, even when the committed tokens have little effect on those positions.

\paragraph{Refreshing a finished block.}
When a block is completed, many of its keys and values were computed before its tokens were final.
Instead of a separate pass, \method{} appends the finished block to the first step of the next block, which runs all loops from noise anyway, and then freezes it into the cache (Figure~\ref{fig:pipeline}d).
A model that takes the noise level as input refreshes the whole block, because that input changes the representation of every position; otherwise only the last $m$ written tokens are refreshed.
Sliding-window models need no refresh, because their window already recomputes written tokens before caching them.

\paragraph{Computation per block.}
A step with $S$ loops evaluates $n_o + S\,n_r$ sequential layers (\S\ref{sec:cost}).
Over a block of $T$ steps, the default decoder evaluates $(T+1)(n_o + R\,n_r)$ layers, whereas \method{} evaluates at least $(n_o + R\,n_r) + (T-1)(n_o + n_r)$: the separate caching pass disappears, and every later step runs at least one loop.
For large $T$, the ratio approaches $(n_o + n_r)/(n_o + R\,n_r)$, about one half for Basil; measured ratios are higher because some steps run more loops (\S\ref{sec:results}, Appendix~\ref{app:cost}).

\begin{table*}[t]
  \centering
  \small
  \setlength{\tabcolsep}{2.4pt}
  \resizebox{\textwidth}{!}{\begin{tabular}{l|cccc|c|cc}
\toprule
\textbf{Decoder} & \textbf{GSM8K}$\,\uparrow$ & \textbf{MATH-500}$\,\uparrow$ & \textbf{MBPP}$\,\uparrow$ & \textbf{HumanEval}$\,\uparrow$ & \textbf{$\Delta$ all (95\% CI)}$\,\uparrow$ & \textbf{Layers/token}$\,\downarrow$ & \textbf{KV copies}$\,\downarrow$ \\
\midrule
\multicolumn{8}{c}{\textit{Default decoding}} \\
\midrule
Default & 72.5 & 45.8 & 33.6 & 44.7 & -- & 16.4 (1.00$\times$) & 29 \\
Default, 2 loops & 65.7 & 41.2 & 33.3 & 41.9 & $-$4.8 {\scriptsize[$-$6.0, $-$3.6]} & 11.1 (0.68$\times$) & 19 \\
Default, 1 loop & 50.2 & 31.7 & 24.7 & 27.2 & $-$17.7 {\scriptsize[$-$19.0, $-$16.3]} & 8.8 (0.54$\times$) & 14 \\
\midrule
\multicolumn{8}{c}{\textit{Existing remedies}} \\
\midrule
LoopMDM & 72.2 & \textbf{46.4} & 34.4 & \underline{45.3} & +0.1 {\scriptsize[$-$0.7, +1.0]} & 14.4 (0.88$\times$) & 29 \\
Basil KV cache & 73.1 & 45.9 & 33.4 & 44.9 & \underline{+0.3 {\scriptsize[$-$0.6, +1.2]}} & 16.3 (0.99$\times$) & 14 \\
Loop Behind & 63.2 & 38.1 & 25.9 & 35.0 & $-$8.7 {\scriptsize[$-$9.9, $-$7.5]} & 9.3 (0.57$\times$) & 14 \\
Continuous Depth Batching & 72.8 & \underline{46.1} & 34.0 & 43.7 & +0.2 {\scriptsize[$-$0.6, +1.1]} & 16.4 (1.00$\times$) & 19 \\
Don't Restart the Loop & 61.6 & 37.5 & 27.7 & 34.8 & $-$9.3 {\scriptsize[$-$10.5, $-$8.1]} & 10.7 (0.66$\times$) & 29 \\
CoFRe & 63.6 & 38.0 & 31.2 & 37.0 & $-$7.3 {\scriptsize[$-$8.5, $-$6.1]} & 9.9 (0.61$\times$) & 29 \\
\midrule
\multicolumn{8}{c}{\textit{Ours}} \\
\midrule
\rowcolor{oursbg} \method{} & \underline{73.4} & 44.0 & \textbf{34.6} & 42.7 & +0.2 {\scriptsize[$-$0.8, +1.2]} & 9.2 (0.56$\times$) & 14 \\
\method{}, 2 loops & \textbf{73.8} & 44.7 & \underline{34.5} & \textbf{45.9} & \textbf{+0.7 {\scriptsize[$-$0.2, +1.7]}} & 10.7 (0.65$\times$) & 14 \\
\method{}, 1 loop & 72.2 & 43.7 & 32.9 & 41.1 & $-$1.0 {\scriptsize[$-$2.0, +0.1]} & 8.4 (0.51$\times$) & 14 \\
\bottomrule
\end{tabular}
}
  \caption{\looseness=-1 Basil 1B on the four test sets (accuracy, \%; three seeds). $\Delta$ all is the paired difference to the default decoder over all 2,483 questions with its 95\% confidence interval. Layers/token counts sequential layers per generated token. Existing remedies are adapted to looped diffusion decoding (\S\ref{sec:setup}). Bold marks the best and underlining the second-best value in a column. \textbf{\emph{Below 0.7 times the default layers, only \method{} and its fixed-loop variants have intervals that include zero.}}}
  \label{tab:basil}
\end{table*}

\subsection{Configuring a New Model}
\label{sec:configure}

The three probes take about 15 minutes on one GPU for roughly 100 questions (Figure~\ref{fig:teaser}B).
They guide cache selection, state handling, and refresh scope; we selected thresholds and loop counts on the design split and chose the stopping signal on the confirmation split (Table~\ref{tab:settings}, Appendix~\ref{app:details}).
The first probe asks what a written token's state predicts: itself (cache the last loop and carry states) or the next token (cache loops~1 and~2 and restart states).
The second asks whether a cold one-loop token loses accuracy when it reads the deep cache: if not, just-written tokens restart; if so, they continue.
The third asks whether the noise level is a model input: if so, the whole finished block is refreshed; otherwise only its last tokens are.
Our study covers six model checkpoints, and we evaluate the probe decisions on three models held out from rule design, Basil 1B-TSD, pretrained LDLM 1.3B, and ALoDLM 8B, covering both block-wise and sliding-window decoding (Appendix~\ref{app:probes}).

\section{Experimental Setup}
\label{sec:setup}

\paragraph{Models and tasks.}
\looseness=-1
We decode Basil~1B, LDLM~1.3B, and ALoDLM~1.7B and 8B in both of ALoDLM's modes.
Accuracy is measured zero-shot on GSM8K \citep{cobbe2021gsm8k}, MATH-500 \citep{hendrycks2021math,lightman2024verify}, MBPP \citep{austin2021mbpp} (all 500 test problems), and HumanEval \citep{chen2021humaneval}, 2,483 questions in total, with greedy decoding and each model's chat format.
We evaluate pretrained LDLM on WikiText-103 using per-token negative log-likelihood, following its language-modeling objective.
On 60 WikiText-103 test articles \citep{merity2017wikitext}, the first 256 tokens form the prompt and the next 256 are revealed in a random order, $k \in \{1, 4\}$ per step; each token's negative log-likelihood is recorded when it is written.

\paragraph{Metrics and statistics.}
\looseness=-1
We report accuracy or per-token loss, layers per token, and KV copies per token, and measure speed on an otherwise idle A100 with 80\,GB.
Basil and LDLM sample their initial states, so we run three seeds and average them per question; ALoDLM is deterministic.
Differences to the default decoder are paired by question, and 95\% confidence intervals come from 10,000 bootstrap resamples.
We report paired differences for each benchmark and across all 2,483 questions, giving each question equal weight in the pooled estimate; HumanEval contributes 164 questions, Table~\ref{tab:basil_bench} reports the benchmark-level results on Basil, and Appendix~\ref{app:flips} the question-level changes.

\paragraph{Protocol.}
Methods and thresholds were designed on the first 2,500 shuffled GSM8K training questions and the WikiText-103 validation set and confirmed on the next 4,973 training questions.
The number of cache copies for ALoDLM was chosen on 1,500 MATH training questions disjoint from MATH-500 (Appendix~\ref{app:alodlm}).

\paragraph{Baselines.}
Besides the default decoder with fewer loops, we compare with remedies from both families of related work (\S\ref{sec:related}), adapted to looped diffusion decoding: the stopping rule of LoopMDM \citep{lee2026loopmdm}; Basil KV cache, a cache of the last loop only, which the Basil authors evaluate with full loops \citep{miele2026basil}; Loop Behind \citep{gong2026loopbehind}, the same cache with one loop per step; Continuous Depth Batching \citep{schwethelm2026cdb}, one first-loop and one last-loop copy; and Don't Restart the Loop \citep{angelis2026restart} and CoFRe \citep{miele2026cofre}, which carry all states or a selection of them, here with the default per-loop cache.
The LoopMDM rule uses a threshold of 0.2 on Basil, as \method{} does, and 0.1 on LDLM; its authors use 0.1, a setting that Table~\ref{tab:grid} also reports for Basil.

\section{Results}
\label{sec:results}

\subsection{Quality and Computation}

On Basil, \method{} achieves accuracy comparable to the default decoder at a little over half of its computation (Table~\ref{tab:basil}).
It uses 56\% of the default sequential layers and stores 14 instead of 29 KV copies per token, and across 2,483 questions the paired accuracy difference is $+0.2$ points (95\% CI $-0.8$ to $+1.2$).
The number of loops also sets the budget: one fixed loop uses 51\% of the default layers at $-1.0$ points (95\% CI $-2.0$ to $+0.1$), adaptive \method{} uses 56\% at $+0.2$, and two fixed loops use 65\% at $+0.7$.

The other two families show the same picture (Table~\ref{tab:other}).
On LDLM, \method{} uses 37.6 of the default 82.2 layers per token with one token per step (0.46$\times$) and 12.6 of 22.2 with four (0.57$\times$), and both settings reduce KV copies per token from 80 to 24.
The per-token loss increases by 0.001 with one token per step and by 0.003 with four, and both intervals include zero (Table~\ref{tab:ldlm_full}).
On ALoDLM, pooled differences range from $-0.9$ to $+0.5$ points across the four settings, and every interval includes zero (Appendix~\ref{app:alodlm}).
\method{} reduces KV storage per token by 50\% at 1.7B and 38\% at 8B; both models retain the original generation schedule because each loop writes tokens, and sequential layers per generated token remain within 1\% of the default.

\looseness=-1 Finally, \method{} carries over to two checkpoints that played no role in its design (Appendix~\ref{app:probes}).
On Basil~1B-TSD it gains 2.3 points on GSM8K and 1.8 on MATH-500 with 0.58 times the layers.
On the pretrained LDLM, the loss changes by $-0.003$ with one token per step and by $+0.012$ with four ($-0.004$ to $+0.027$), at 0.46 and 0.57 times the layers.

\begin{table*}[t]
  \centering
  \footnotesize
  \setlength{\tabcolsep}{2.2pt}
  \begin{minipage}[t]{0.525\textwidth}\centering\vspace{0pt}\begin{tabular}{l|cc|cc}
\toprule
\multirow{2}{*}{\textbf{LDLM 1.3B}} & \multicolumn{2}{c|}{\textbf{$\Delta$ loss}} & \multirow{2}{*}{\textbf{Layers}} & \multirow{2}{*}{\textbf{KV}} \\
 & \textbf{1 token} & \textbf{4 tokens} & & \\
\midrule
Default & 3.096 & 3.354 & 1.00$\times$ & 80 \\
Default, 4 loops & +0.044 {\scriptsize[.034, .054]} & +0.046 & 0.60$\times$ & 48 \\
LoopMDM stopping & \underline{+0.016 {\scriptsize[.010, .023]}} & +0.015 & 0.72$\times$ & 80 \\
Last-loop cache & +0.038 {\scriptsize[.031, .044]} & +0.031 & 1.00$\times$ & 24 \\
\rowcolor{oursbg} \method{} & \textbf{+0.001 {\scriptsize[$-$.008, .009]}} & +0.003 & 0.46$\times$ & 24 \\
\bottomrule
\end{tabular}
\end{minipage}\hfill
  \begin{minipage}[t]{0.455\textwidth}\centering\vspace{0pt}\begin{tabular}{l|cc|cc|c}
\toprule
\multirow{2}{*}{\textbf{ALoDLM}} & \multicolumn{2}{c|}{\textbf{1.7B}} & \multicolumn{2}{c|}{\textbf{8B}} & \textbf{KV} \\
 & \textbf{tok.} & \textbf{par.} & \textbf{tok.} & \textbf{par.} & \textbf{1.7B/8B} \\
\midrule
Default & 69.8 & 66.7 & 83.3 & 81.0 & 112/84 \\
Last-loop cache & $-$1.8 & $-$9.5 & $-$1.9 & $-$1.6 & 28/36 \\
First+last cache & \underline{+0.2} & $-$3.0 & \underline{+0.2} & \underline{+0.1} & 56/52 \\
Carry all states & $-$9.7 & \textbf{0.0} & $-$20.7 & $-$9.4 & 112/84 \\
\rowcolor{oursbg} \method{} & \textbf{+0.4} & \underline{$-$0.9} & \textbf{+0.5} & \textbf{+0.2} & 56/52 \\
\bottomrule
\end{tabular}
\end{minipage}
  \caption{\textbf{Left:} LDLM, change in per-token loss with one or four tokens written per step (lower is better; the default row gives the loss), layers relative to the default with one token per step, and KV copies. \textbf{Right:} ALoDLM, macro accuracy of the default decoder (\%) and pooled paired differences over all 2,483 questions in token-by-token (tok.) and parallel (par.) mode, with KV copies at 1.7B and 8B. Layers per token change by at most 1\% except for the last-loop cache in parallel mode. Bold marks the best and underlining the second-best difference.}
  \label{tab:other}
\end{table*}

\subsection{Comparison with Existing Remedies}

\begin{figure}[t]
  \centering
  \includegraphics[width=\columnwidth]{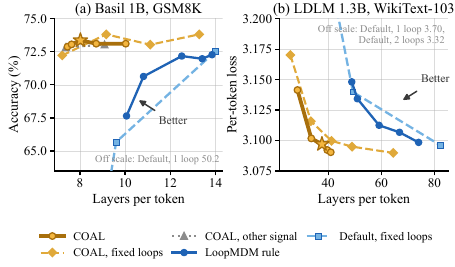}
  \caption{Quality against computation as the loops per step vary; the star marks the setting used elsewhere. \textbf{\emph{\method{} gives the best trade-off on both models.}}}
  \label{fig:tradeoff}
\end{figure}

Existing remedies either keep accuracy or save computation, but not both.
Figure~\ref{fig:tradeoff} makes this explicit by sweeping how the loops of a step are chosen.
Running fewer fixed loops or loosening the LoopMDM threshold gives up quality quickly, whereas \method{} holds its quality as computation drops, so its curves lie above (Basil) or below (LDLM) and to the left of all others; on LDLM, adaptive looping also beats fixed loops at equal layers.
On Basil 1B, the GSM8K accuracy of \method{} ranges from 72.9\% to 73.4\% across the tested state-change thresholds from 0.1 to 0.3, with the other decoder settings fixed (Tables~\ref{tab:basil} and~\ref{tab:grid}), whereas the LoopMDM rule loses 1.9 points at 0.3 and 4.9 at 0.4.

\looseness=-1 Table~\ref{tab:basil} shows the same trade-off among the remedies themselves.
Those with accuracy comparable to the default, such as LoopMDM and Basil KV cache, still compute at least 0.88 times the default layers.
Those that compute less lose accuracy: Loop Behind, whose tokens read the deep cache cold, drops 8.7 points, and Don't Restart the Loop and CoFRe, which carry states but keep a cache for every loop, drop 9.3 and 7.3.
Carried states and a single deep cache pay off only in combination, which is exactly what \method{} provides.
Two diagnostic variants motivate the ALoDLM configuration: last-loop caching reduces pooled accuracy by up to 9.5 points, and carrying all states by up to 20.7 points (Table~\ref{tab:other}); \method{} therefore restarts states and caches the first two loops on ALoDLM.

\subsection{Wall-Clock Speed and Memory}

\begin{figure}[t]
  \centering
  \includegraphics[width=\columnwidth]{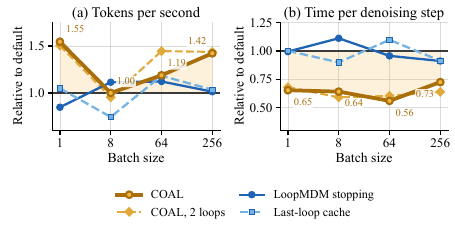}
  \caption{Speed on Basil (one A100), relative to the default decoder. \textbf{\emph{Mean denoising-step time is lower with \method{} at all four tested batch sizes.}}}
  \label{fig:speed}
\end{figure}

The saved layers shorten the mean denoising step at every tested batch size (Figure~\ref{fig:speed}; Appendix~\ref{app:speed}).
On Basil, a denoising step takes 0.56 to 0.73 times as long as with the default decoder.
On Basil, \method{} achieves throughput ratios of 1.55$\times$, 1.00$\times$, 1.19$\times$, and 1.42$\times$ relative to the default decoder at batch sizes 1, 8, 64, and 256, respectively (Figure~\ref{fig:speed}a).
Since each batch waits for its longest answer, scheduling requests by their remaining work is a direction for improving batched throughput further.
On ALoDLM, \method{} reduces KV storage by 50\% at 1.7B and 38\% at 8B while retaining the original generation schedule, and in parallel mode a batch of 256 questions fits on one GPU with \method{} but not with the default decoder.
Throughput varies with batch size and decoding mode, ranging from 0.94$\times$ to 1.46$\times$ the default across directly comparable settings.

\section{Analysis}
\label{sec:analysis}

\begin{figure}[t]
  \centering
  \includegraphics[width=\columnwidth]{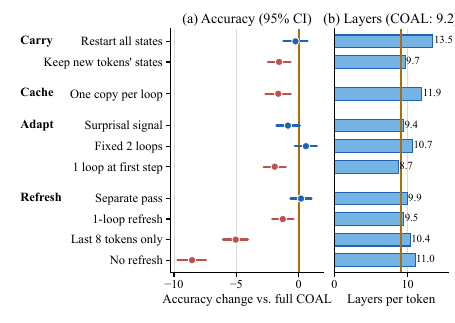}
  \caption{\looseness=-1 Ablation on Basil 1B: each row changes one part of \method{}; accuracy changes are pooled paired differences, and red marks a significant loss. \textbf{\emph{Every change costs accuracy or computation.}}}
  \label{fig:ablation}
\end{figure}

\paragraph{Effects of each part.}
Figure~\ref{fig:ablation} changes one part of \method{} at a time, separating the effects on accuracy, computation, and cache size.
With adaptive stopping, carrying states reduces the layer count from 13.5 to 9.2 per token, with a 0.3-point accuracy gain, because restarted states make the stopping rule run more loops.
On Basil, retaining newly written states or keeping a copy per loop each reduces accuracy by 1.6 points relative to full \method{}.
Full \method{} refreshes the completed block during the next block's first step; relative to this configuration, immediate caching lowers accuracy by 8.6 points, refreshing only the last eight tokens lowers it by 5.0, and a one-loop refresh lowers it by 1.3, while a separate refresh pass changes accuracy by $+0.2$ points and adds 0.7 layers per token.

\paragraph{Carried states make adaptive stopping effective.}
The LoopMDM stopping rule saves 12\% of the layers when added to the default decoder, but 44\% when combined with carried states in \method{}, at comparable accuracy (Table~\ref{tab:basil}).
At a fixed budget of one loop per step, carrying states improves Basil's accuracy by 7.7 points (95\% CI $+6.5$ to $+8.9$).
On LDLM, adaptive stopping reduces per-token loss by 0.010 at matched layer counts (95\% CI for the reduction 0.002 to 0.019).

\begin{figure}[t]
  \centering
  \includegraphics[width=\columnwidth]{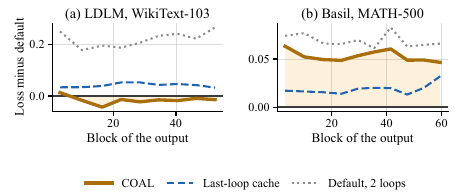}
  \caption{\looseness=-1 Loss gap to the default decoder along long outputs. \textbf{\emph{The gap does not grow with length.}}}
  \label{fig:length}
\end{figure}

\paragraph{The gap does not grow with length.}
The loss gap to the default decoder remains stable over the measured output lengths (Figure~\ref{fig:length}).

\paragraph{Changed answers balance out.}
On Basil, correctness changes on 14.2\% to 20.7\% of question--seed pairs across benchmarks, compared with 14.1\% to 20.5\% disagreement between default-decoder seeds (Appendix~\ref{app:flips}).
Gains and losses balance: no test set shows a significant difference.

\section{Conclusion}
\label{sec:conclusion}

\looseness=-1 Looped diffusion language models revisit the same positions at every denoising step, so each step can serve as additional loops.
\method{} exploits this property: it carries loop states, keeps one cache copy per layer, and runs additional loops only when needed.
Without retraining, it achieves quality comparable to the default decoder on three model families while computing fewer layers on block-wise models and storing fewer keys and values on all of them.

\section*{Limitations}

\looseness=-1 Our evaluation focuses on three representative families of looped diffusion language models.
As new architectures emerge, extending \method{} to a broader range of model designs and decoding schedules would be an interesting direction for future work.
Further improvements in batching and hardware-aware scheduling may also help translate the computational savings of \method{} into additional throughput gains across diverse deployment settings.

\bibliography{custom}

\clearpage
\appendix

\section{Notation and Cost Model}
\label{app:cost}

\begin{table}[!t]
  \centering
  \small
  \setlength{\tabcolsep}{4pt}
  \begin{tabular}{l|p{5.6cm}}
    \toprule
    \textbf{Symbol} & \textbf{Meaning} \\
    \midrule
    $B$ & block size, 32 positions \\
    $\mathcal{V}$ & vocabulary \\
    $t$, $T$ & denoising step and number of steps of a block \\
    $P$, $F$, $Q$ & prelude, shared block, coda \\
    $n_o$, $n_r$ & layers outside / inside the shared block \\
    $N_{\text{layer}}$, $N_{\text{KV}}$ & layers per token; KV copies per token \\
    $R$ & loops per step of the default decoder \\
    $S_t$ & loops run by \method{} at step $t$ \\
    $S_{\max}$ & cap on the loops of a later step (4) \\
    $h^{(r)}_t$ & loop state of the block after loop $r$ of step $t$ \\
    $e_t$ & prelude output of the block at step $t$ \\
    $\mathcal{C}$, $\mathcal{C}^{(r)}$ & KV cache of earlier blocks (at loop $r$) \\
    $c$ & KV copies per shared layer kept by \method{} \\
    $m$ & written tokens refreshed with the next block \\
    $W_t$, $O_t$ & positions committed at step $t$; open positions \\
    $\epsilon$ & state-change threshold (0.2, Basil) \\
    $\tau$ & surprisal threshold (2 nats, LDLM) \\
    $\rho$, $\kappa$ & contraction factor of a loop; cache sensitivity \\
    \bottomrule
  \end{tabular}
  \caption{Notation used in the paper and the appendix.}
  \label{tab:notation}
\end{table}

Table~\ref{tab:notation} collects the notation. A looped model has $n_o$ layers outside the shared block (the prelude and the coda) and $n_r$ layers inside it.

\paragraph{Sequential layers.}
A step that runs $S$ loops evaluates $n_o + S\,n_r$ layers one after another. Over a block of $B$ tokens written in $T$ steps,
\begin{equation}
  N_{\text{layer}} = \frac{1}{B}\Big[\sum_{t=1}^{T} \big(n_o + S_t\, n_r\big) + \delta\,\big(n_o + R\, n_r\big)\Big],
  \label{eq:layers}
\end{equation}
where the default decoder has $S_t = R$ for every step and $\delta = 1$ for its separate caching pass, which gives Equation~\ref{eq:cost}, whereas \method{} has $S_1 = R$, $S_t \ge 1$ afterwards, and $\delta = 0$ because the finished block is recomputed within the next block's first step. With Basil's constants ($n_o = 9$, $n_r = 5$, $R = 4$), a block takes $T \approx 16$ steps on average over the four test sets, from about 14 on GSM8K to 19 on MBPP. The default decoder then needs $16 \times 29 + 29 = 493$ layers per block, or 15.4 per token, and \method{} needs at least $29 + 15 \times 14 = 239$ if every later step runs a single loop, a ratio of 0.48. The default decoder's measured 16.4 layers per token (Table~\ref{tab:basil}) exceeds 15.4 mainly because the last block of an answer ends at the stop token and is only partly filled, yet it is evaluated in full. The measured ratio of 0.56 lies above the bound because some steps run a second loop.

\paragraph{KV copies.}
The default decoder keeps $n_o + R\,n_r$ copies per token (Equation~\ref{eq:cost}), one per loop in every shared layer and one in every other layer, and \method{} keeps $c$ copies per shared layer ($c = 1$, or $c = 2$ for next-token models):
\begin{equation}
  \frac{N_{\text{KV}}^{\method{}}}{N_{\text{KV}}^{\text{default}}} = \frac{n_o + c\, n_r}{n_o + R\, n_r}.
  \label{eq:copies}
\end{equation}
Table~\ref{tab:arch} recovers $n_o$ and $n_r$ from the copy counts measured in our runs and checks that the memory per copy is the same for both decoders. The ratio is lowest when most layers are shared: all 28 layers of ALoDLM~1.7B loop, so its cache halves, whereas 20 of the 36 layers of ALoDLM~8B lie outside the shared block, which is why its cache shrinks only to 0.62.

\begin{table}[!t]
  \centering
  \footnotesize
  \setlength{\tabcolsep}{2.6pt}
  \resizebox{\columnwidth}{!}{\begin{tabular}{l|ccc|c|ccc|c}
\toprule
\textbf{Model} & \textbf{$n_o$} & \textbf{$n_r$} & \textbf{$R$} & \textbf{$c$} & \textbf{default} & \textbf{\method{}} & \textbf{ratio} & \textbf{KB/copy} \\
\midrule
Basil 1B & 9 & 5 & 4 & 1 & 29 & 14 & 0.48 & 8 \\
LDLM 1.3B & 16 & 8 & 8 & 1 & 80 & 24 & 0.30 & 6 \\
ALoDLM 1.7B & 0 & 28 & 4 & 2 & 112 & 56 & 0.50 & 4 \\
ALoDLM 8B & 20 & 16 & 4 & 2 & 84 & 52 & 0.62 & 4 \\
\bottomrule
\end{tabular}
}
  \caption{Architecture constants recovered from the measured KV copies per token with Equation~\ref{eq:copies}. KB/copy is the measured KV memory per token divided by the copies; it is identical for the default decoder and \method{}.}
  \label{tab:arch}
\end{table}

\section{Theory}
\label{app:theory}

Let $h$ denote the loop states of a block, $u$ its current tokens, and $\mathcal{C}$ the cache, so that one loop computes $h \leftarrow F(h; u, \mathcal{C})$ with fixed point $h^\ast(u, \mathcal{C})$. We make two assumptions.
\begin{itemize}
  \item \looseness=-1 (A1) A loop contracts the error: $\lVert F(h; u, \mathcal{C}) - h^\ast \rVert \le \rho\, \lVert h - h^\ast \rVert$ with $\rho < 1$.
  \item (A2) A loop depends smoothly on the cache: $\lVert F(h; u, \mathcal{C}) - F(h; u, \mathcal{C}') \rVert \le \kappa\, \lVert \mathcal{C} - \mathcal{C}' \rVert$.
\end{itemize}
\looseness=-1 The fixed-point analysis assumes contraction (A1). On Basil, the change between successive loops falls from 0.45 to 0.07. LDLM approximately follows this pattern, whereas ALoDLM degrades beyond four loops (Figure~\ref{fig:mech_full}c). We therefore restart states on ALoDLM. Proposition~\ref{prop:surprisal} is independent of (A1).

\begin{proposition}[Warm starts]
Let $D$ be the distance from noise to $h^\ast$ and $\Delta$ the distance that $h^\ast$ moves between consecutive steps. Under (A1), a sufficient condition for error at most $e$ is $S \ge \log(D/e) / \log(1/\rho)$ loops from noise, or $S \ge \log(1 + \Delta/e) / \log(1/\rho)$ loops from a previous state with error at most $e$.
\end{proposition}
\begin{proof}
\looseness=-1 By (A1), the error after $S$ loops from noise is at most $\rho^S D$. A warm start enters the step with error at most $e + \Delta$ by the triangle inequality, since the previous state was within $e$ of the old fixed point, which lies within $\Delta$ of the new one; after $S$ loops the error is at most $\rho^S (e + \Delta)$. Requiring each bound to be at most $e$ and solving for $S$ gives the claim.
\end{proof}
Because a step commits only a few tokens, $\Delta$ is much smaller than $D$, and the ratio of the two bounds, $\log(D/e) / \log(1 + \Delta / e)$, measures how many loops a warm start saves.

\begin{proof}[Proof of Proposition~\ref{prop:surprisal}]
Take any $x_O$ with $p(x_O \mid x_W) > 0$. Since $p(x_O, x_W) \le p(x_O)$, we have $p(x_O \mid x_W) = p(x_O, x_W) / p(x_W) \le p(x_O) / p(x_W)$, so $p(x_O) > 0$ and $\log \big(p(x_O \mid x_W) / p(x_O)\big) \le -\log p(x_W)$. Taking the expectation under $p(x_O \mid x_W)$, over which the KL sum runs, gives the claim. Proposition~\ref{prop:surprisal} uses the joint probability of the committed tokens. For multiple commitments, we approximate their joint surprisal by summing the per-position surprisals; this expression is exact when the joint probability factorizes across the committed positions.
\end{proof}

\begin{proposition}[Total change of a block]
Let $W_1, \dots, W_T$ be the positions committed in the steps of a block and $O_t$ the positions still open after step $t$. Then
\begin{align*}
  &\textstyle\sum_{t=1}^{T} \mathrm{KL}\big(p(x_{O_t} \mid x_{W_{\le t}}) \,\Vert\, p(x_{O_t} \mid x_{W_{< t}})\big) \\
  &\qquad\le -\log p(x_{1:B}).
\end{align*}
\label{prop:total}
\end{proposition}
\begin{proof}
Proposition~\ref{prop:surprisal} holds for any distribution, in particular for $p(\cdot \mid x_{W_{<t}})$, which bounds the $t$-th term by $-\log p(x_{W_t} \mid x_{W_{<t}})$. By the chain rule, these terms sum to $-\log p(x_{W_1}, \dots, x_{W_T}) = -\log p(x_{1:B})$.
\end{proof}
The block's negative log-likelihood bounds the cumulative KL divergence induced by successive commitments. This motivates using commitment surprisal to guide the allocation of extra loops.

\begin{proposition}[Warm states and a deep cache]
Let $\varepsilon_i$ be the error of the cache read at loop $i$. After one step, $e_t \le \rho^S (e_{t-1} + \Delta) + \kappa \sum_{i=1}^{S} \rho^{S-i} \varepsilon_i$.
\label{prop:warmdeep}
\end{proposition}
\begin{proof}
Let $g_i$ be the error after loop $i$ of step $t$, with $g_0 \le e_{t-1} + \Delta$ as in the proof of the warm-start proposition. Loop $i$ reads a cache with error $\varepsilon_i$, so by (A1) and (A2), $g_i \le \rho\, g_{i-1} + \kappa\, \varepsilon_i$. Unrolling this recursion over $S$ loops gives $g_S \le \rho^S g_0 + \kappa \sum_{i=1}^{S} \rho^{S-i} \varepsilon_i$, and $e_t = g_S$.
\end{proof}
With one copy per loop, the first loop reads the shallowest and least accurate copy; with a single deep copy every loop reads the most accurate one. For a single loop, the bound contains two terms: a warm start reduces the initial state error, while the cache contributes $\kappa \varepsilon_1$. This separation motivates pairing a warm start with a deep cache on Basil and LDLM (Figure~\ref{fig:analysis}a--b).

\begin{proposition}[Refreshing]
$\lVert h^\ast(u, \mathcal{C}) - h^\ast(u, \mathcal{C}') \rVert \le \kappa \lVert \mathcal{C} - \mathcal{C}' \rVert / (1 - \rho)$.
\end{proposition}
\begin{proof}
Write $h^\ast = F(h^\ast; u, \mathcal{C})$ and $h'^\ast = F(h'^\ast; u, \mathcal{C}')$. Then $\lVert h^\ast - h'^\ast \rVert \le \lVert F(h^\ast; u, \mathcal{C}) - F(h'^\ast; u, \mathcal{C}) \rVert + \lVert F(h'^\ast; u, \mathcal{C}) - F(h'^\ast; u, \mathcal{C}') \rVert \le \rho \lVert h^\ast - h'^\ast \rVert + \kappa \lVert \mathcal{C} - \mathcal{C}' \rVert$, using that $F(\cdot\,; u, \mathcal{C})$ is a contraction with factor $\rho$ around its fixed point (A1). Rearranging gives the claim.
\end{proof}
\looseness=-1 The bound depends on the discrepancy between caches and is independent of the number of loops run by the current token. Refreshing the finished block addresses this discrepancy directly, and Figure~\ref{fig:ablation} measures the benefit of refreshing on Basil. The probes of \S\ref{sec:configure} measure which loop a next-token model should cache and whether committed tokens should restart.

\section{Algorithm}
\label{app:algorithm}

\begin{algorithm}[!t]
\caption{\method{} for block-wise looped diffusion models}
\label{alg:coal}
\begin{algorithmic}[1]
\small
\Require cache $\mathcal{C}$ (one KV copy per layer), signal and threshold, restart rule, refresh size $m$
\For{each block $k$}
  \State $h \gets$ noise; $S \gets R$ \Comment{first step: all loops}
  \State append the last $m$ tokens of block $k{-}1$ to this step
  \For{$t = 1, 2, \dots$ until block $k$ is written}
    \If{$t > 1$}
      \State $S \gets 1$
      \If{restart rule} $h[W_{t-1}] \gets$ noise \EndIf
    \EndIf
    \State $e \gets P(x_t)$; $r \gets 0$
    \Repeat
      \State $h' \gets F(h, e; \mathcal{C})$; overwrite $\mathcal{C}$ with the new KV
      \State $r \gets r + 1$; $\delta \gets \lVert h' - h \rVert / \lVert h' \rVert$; $h \gets h'$
    \Until{$r \ge S$ \textbf{and} ($t = 1$ \textbf{or} settled$(\delta, s_{t-1})$ \textbf{or} $r = S_{\max}$)}
    \State write the confident tokens $W_t$ from $Q(h)$
    \State $s_t \gets -\sum_{i \in W_t} \log p(x_i)$
  \EndFor
  \State freeze the refreshed tokens of block $k{-}1$ in $\mathcal{C}$
\EndFor
\end{algorithmic}
\end{algorithm}

\looseness=-1 Algorithm~\ref{alg:coal} summarizes \method{} for block-wise models. The test settled$(\delta, s_{t-1})$ is $\delta \le \epsilon$ for the state-change rule (Basil) and $s_{t-1} \le \tau$ for the surprisal rule (LDLM), in which case a step with $s_{t-1} > \tau$ runs all $S_{\max}$ loops at once. For next-token models such as ALoDLM, \method{} preserves the sliding-window schedule and restarts states. Each token leaving the window keeps two KV copies per shared layer, and readers use the first copy in loop~1 and the second in later loops.

\section{Implementation Details}
\label{app:details}

\begin{table*}[!t]
  \centering
  \footnotesize
  \setlength{\tabcolsep}{3pt}
  \begin{tabular}{>{\raggedright\arraybackslash}p{3.6cm}|>{\raggedright\arraybackslash}p{2.85cm}>{\raggedright\arraybackslash}p{2.85cm}>{\raggedright\arraybackslash}p{2.85cm}>{\raggedright\arraybackslash}p{2.6cm}}
    \toprule
    \textbf{Setting} & \textbf{Basil 1B} & \textbf{LDLM 1.3B} & \textbf{ALoDLM 1.7B} & \textbf{ALoDLM 8B} \\
    \midrule
    Decoding unit & block of 32 & block of 32 & sliding window & sliding window \\
    Default loops per step ($R$) & 4 & 8 & up to 4 & up to 4 \\
    \method{}: loops at a block's first step & 4 & 8 & default & default \\
    \method{}: loops on later steps & 1, up to 4 & 1 or 4 & default & default \\
    \method{}: signal for extra loops & state change $> 0.2$ & surprisal $> 2$ nats & -- & -- \\
    \method{}: just-written tokens & restart from noise & continue & default & default \\
    \method{}: refresh of a finished block & whole block, 4 loops & last 4 tokens & window & window \\
    \method{}: KV copies per shared layer & 1 (last loop) & 1 (last loop) & 2 (loops 1 and 2) & 2 (loops 1 and 2) \\
    Commit rule & top-1 + top-8 with entropy $\le 0.3$ & fixed answers, $k \in \{1, 4\}$ & one token per loop, $q = 0.4$ / entropy $< 0.4$ & same as 1.7B \\
    Seeds & 3 & 3 & 1 (deterministic) & 1 (deterministic) \\
    \bottomrule
  \end{tabular}
  \caption{Settings of the default decoder and of \method{} per model. ``Default'' means that \method{} keeps the authors' decoding schedule.}
  \label{tab:settings}
\end{table*}

\paragraph{Decoding.}
Table~\ref{tab:settings} lists the settings per model. Basil commits, at each step, its most confident token and every token among its eight most likely whose entropy is at most 0.3. ALoDLM's token-by-token mode writes one token per loop with $q = 0.4$, and its parallel mode writes every token whose entropy is below 0.4. We use greedy, zero-shot decoding with each model's chat template and cap generation at 1,024 new tokens, or 4,096 on MATH-500. When memory runs out, the batch size halves; this does not change any answer, which unit tests verify against a reference implementation that decodes one token at a time. All decoders run in one engine of our own. Basil's default decoder reproduces the published accuracies (72.5, 45.8, 33.6, and 44.7 against 73, 46, 35, and 45). Development ran on 96\,GB H20 GPUs and all reported experiments on 80\,GB A100 GPUs.

\paragraph{\method{}.}
The thresholds and loop counts in Table~\ref{tab:settings} were chosen on the design split. The confirmation split selected the state-change rule for Basil, which matched the default decoder, and the surprisal rule for LDLM, which had the lower loss.

\paragraph{Data.}
The design split consists of the first 2,500 questions of a fixed shuffle of the GSM8K training set and the WikiText-103 validation set; the confirmation split consists of the next 4,973 training questions and 59 unused validation articles. The test sets are GSM8K (1,319 questions), MATH-500 (500), MBPP (500), HumanEval (164), and 60 WikiText-103 test articles. The questions used to choose ALoDLM's cache copies (Appendix~\ref{app:alodlm}) are the first 1,500 of a fixed shuffle of the MATH training set, excluding the problems of MATH-500 (11,997 remain).

\paragraph{Scoring and statistics.}
Mathematical answers are compared after extracting the final or boxed answer; code is scored by running the benchmark's tests in a separate process with limits on time, memory, and file size. For a decoder $a$ and the default decoder $b$, the reported difference is $\bar{\Delta} = \frac{1}{N}\sum_{q=1}^{N} (a_q - b_q)$, where $a_q$ is the accuracy on question $q$ averaged over seeds. Its 95\% interval is the 2.5th to 97.5th percentile of $\bar{\Delta}$ over 10,000 resamples of the questions, drawn within each benchmark; the pooled difference treats all 2,483 questions as one set.

\paragraph{Compute.}
The experiments of the paper occupied A100 GPUs for about 70 hours. Because runs often shared a GPU, their run times add up to about 105 hours: 33 for the main tables, 7 for speed, 1 for the analyses of \S\ref{sec:motivation}, 23 for the ablation, 14 for sensitivity, 1 for long outputs, 9 for non-looped caches, 3 for held-out models, and 15 for the unseen questions.

\begin{table}[!t]
  \centering
  \footnotesize
  \setlength{\tabcolsep}{3pt}
  \begin{tabular}{l|l}
    \toprule
    \textbf{Artifact} & \textbf{License} \\
    \midrule
    ALoDLM 1.7B and 8B & CC BY-NC 4.0 \\
    Basil 1B and 1B-TSD & Apache-2.0 (model card) \\
    LDLM 1.3B (two checkpoints) & MIT \\
    GSM8K & MIT \\
    MATH and MATH-500 & MIT \\
    MBPP & CC BY 4.0 \\
    HumanEval & MIT \\
    WikiText-103 & CC BY-SA 3.0 \\
    \bottomrule
  \end{tabular}
  \caption{\looseness=-1 Models and datasets used, with their licenses; we use all of them for research only.}
  \label{tab:licenses}
\end{table}

\paragraph{Artifacts.}
Table~\ref{tab:licenses} lists the models and datasets with their licenses. We use ALoDLM for research under its noncommercial license.

\section{Additional Results}
\label{app:more}

\begin{table*}[!t]
  \centering
  \small
  \setlength{\tabcolsep}{4pt}
  \begin{tabular}{l|cccc}
\toprule
\textbf{Decoder} & \textbf{GSM8K} & \textbf{MATH-500} & \textbf{MBPP} & \textbf{HumanEval} \\
\midrule
Default, 2 loops & $-$6.8 {\scriptsize[$-$8.5, $-$5.2]} & $-$4.6 {\scriptsize[$-$7.3, $-$2.0]} & $-$0.3 {\scriptsize[$-$2.5, +1.9]} & $-$2.8 {\scriptsize[$-$6.9, +1.2]} \\
Default, 1 loop & $-$22.3 {\scriptsize[$-$24.4, $-$20.2]} & $-$14.1 {\scriptsize[$-$16.9, $-$11.4]} & $-$8.9 {\scriptsize[$-$11.7, $-$6.3]} & $-$17.5 {\scriptsize[$-$22.2, $-$12.8]} \\
LoopMDM stopping & $-$0.3 {\scriptsize[$-$1.4, +0.8]} & +0.6 {\scriptsize[$-$1.5, +2.7]} & +0.8 {\scriptsize[$-$1.1, +2.7]} & +0.6 {\scriptsize[$-$3.0, +4.3]} \\
Last-loop cache & +0.6 {\scriptsize[$-$0.7, +1.8]} & +0.1 {\scriptsize[$-$2.1, +2.3]} & $-$0.2 {\scriptsize[$-$2.1, +1.7]} & +0.2 {\scriptsize[$-$4.3, +4.7]} \\
Last-loop cache, 1 loop & $-$9.3 {\scriptsize[$-$11.0, $-$7.6]} & $-$7.7 {\scriptsize[$-$10.3, $-$5.1]} & $-$7.7 {\scriptsize[$-$10.3, $-$5.3]} & $-$9.8 {\scriptsize[$-$14.6, $-$5.1]} \\
First+last cache & +0.3 {\scriptsize[$-$0.8, +1.4]} & +0.3 {\scriptsize[$-$1.8, +2.4]} & +0.4 {\scriptsize[$-$1.4, +2.2]} & $-$1.0 {\scriptsize[$-$5.1, +3.3]} \\
Carry all states & $-$10.9 {\scriptsize[$-$12.7, $-$9.2]} & $-$8.3 {\scriptsize[$-$10.8, $-$5.7]} & $-$5.9 {\scriptsize[$-$8.3, $-$3.7]} & $-$10.0 {\scriptsize[$-$14.4, $-$5.5]} \\
Carry states selectively & $-$8.9 {\scriptsize[$-$10.7, $-$7.2]} & $-$7.8 {\scriptsize[$-$10.4, $-$5.2]} & $-$2.4 {\scriptsize[$-$4.8, $-$0.1]} & $-$7.7 {\scriptsize[$-$11.6, $-$3.9]} \\
\rowcolor{oursbg} \method{} & +0.9 {\scriptsize[$-$0.4, +2.1]} & $-$1.8 {\scriptsize[$-$4.3, +0.7]} & +1.0 {\scriptsize[$-$1.2, +3.2]} & $-$2.0 {\scriptsize[$-$5.9, +1.8]} \\
\method{}, 2 loops & +1.3 {\scriptsize[+0.1, +2.6]} & $-$1.1 {\scriptsize[$-$3.5, +1.4]} & +0.9 {\scriptsize[$-$1.3, +3.1]} & +1.2 {\scriptsize[$-$2.8, +5.5]} \\
\method{}, 1 loop & $-$0.3 {\scriptsize[$-$1.6, +1.1]} & $-$2.1 {\scriptsize[$-$4.7, +0.5]} & $-$0.7 {\scriptsize[$-$2.8, +1.6]} & $-$3.7 {\scriptsize[$-$8.1, +0.6]} \\
\bottomrule
\end{tabular}

  \caption{Basil 1B: paired accuracy difference to the default decoder on each test set, with 95\% confidence intervals (three seeds).}
  \label{tab:basil_bench}
\end{table*}

\subsection{Basil on Each Test Set and Each Seed}
\label{app:basil}

Table~\ref{tab:basil_bench} breaks Table~\ref{tab:basil} down by test set. No difference of \method{} excludes zero, and with two loops per step \method{} is better than the default decoder on GSM8K ($+1.3$ points, 95\% CI $+0.1$ to $+2.6$). Every remedy that saves comparable computation loses on all four test sets.

Table~\ref{tab:basil_seeds} reports accuracy over all 2,483 questions for each seed. Seeds move a decoder by up to about one point, which is why Basil and LDLM are run with three seeds and compared per question. Figure~\ref{fig:teaser} reports macro-averaged accuracy across the four benchmarks, whereas Table~\ref{tab:basil_seeds} reports question-level accuracy pooled over all 2,483 questions. All paired differences are computed before rounding.

\begin{table}[!t]
  \centering
  \footnotesize
  \setlength{\tabcolsep}{3pt}
  \begin{tabular}{l|ccc|cc}
\toprule
\textbf{Decoder} & \textbf{seed 0} & \textbf{seed 1} & \textbf{seed 2} & \textbf{mean} & \textbf{s.d.} \\
\midrule
Default & 57.3 & 58.0 & 57.0 & 57.5 & 0.42 \\
Default, 2 loops & 52.0 & 53.1 & 53.0 & 52.7 & 0.51 \\
LoopMDM stopping & 57.2 & 58.4 & 57.2 & 57.6 & 0.56 \\
Last-loop cache & 57.6 & 57.6 & 58.2 & 57.8 & 0.28 \\
First+last cache & 57.9 & 57.5 & 57.7 & 57.7 & 0.15 \\
\rowcolor{oursbg} \method{} & 57.1 & 57.9 & 57.9 & 57.6 & 0.39 \\
\method{}, 2 loops & 58.8 & 57.8 & 58.1 & 58.2 & 0.42 \\
\method{}, 1 loop & 56.8 & 56.9 & 55.9 & 56.5 & 0.46 \\
\bottomrule
\end{tabular}

  \caption{Basil 1B: accuracy (\%) over all 2,483 questions pooled, for each of the three noise seeds.}
  \label{tab:basil_seeds}
\end{table}

\subsection{Full LDLM Results}
\label{app:ldlm}

\looseness=-1 Table~\ref{tab:ldlm_full} lists every decoder on LDLM. Reading the deepest cache with one loop and a cold state (last-loop cache, 1 loop) raises the loss from 3.10 to 8.76, whereas carrying states with a per-loop cache keeps it near 3.6; only their combination in \method{} is comparable to the default decoder. With four tokens per step, the loss increase relative to the default is $+0.292$ for one fixed loop, $+0.102$ for two fixed loops, and $+0.003$ for adaptive \method{}. On the held-out checkpoint (Table~\ref{tab:ldlm0}), restarting newly written tokens gives $+0.309$, compared with $+0.012$ when their states continue.

\begin{table}[!t]
  \centering
  \footnotesize
  \setlength{\tabcolsep}{2.2pt}
  \resizebox{\columnwidth}{!}{\begin{tabular}{l|cc|cc}
\toprule
\textbf{Decoder} & \textbf{Loss} & \textbf{$\Delta$ (95\% CI)} & \textbf{Layers/token} & \textbf{KV} \\
\midrule
\multicolumn{5}{c}{\textit{1 token per step}} \\
\midrule
Default & 3.096 & -- & 82.2 (1.00$\times$) & 80 \\
Default, 4 loops & 3.140 & +0.044 {\scriptsize[+0.034, +0.054]} & 49.3 (0.60$\times$) & 48 \\
Default, 2 loops & 3.324 & +0.228 {\scriptsize[+0.208, +0.248]} & 32.9 (0.40$\times$) & 32 \\
Default, 1 loop & 3.704 & +0.608 {\scriptsize[+0.576, +0.641]} & 24.7 (0.30$\times$) & 24 \\
LoopMDM stopping & 3.112 & +0.016 {\scriptsize[+0.010, +0.023]} & 59.2 (0.72$\times$) & 80 \\
Last-loop cache & 3.134 & +0.038 {\scriptsize[+0.031, +0.044]} & 82.2 (1.00$\times$) & 24 \\
Last-loop cache, 1 loop & 8.761 & +5.665 {\scriptsize[+5.427, +5.904]} & 27.9 (0.34$\times$) & 24 \\
First+last cache & 3.117 & +0.021 {\scriptsize[+0.015, +0.026]} & 82.2 (1.00$\times$) & 32 \\
Carry all states & 3.599 & +0.503 {\scriptsize[+0.474, +0.532]} & 27.9 (0.34$\times$) & 80 \\
Carry states selectively & 3.634 & +0.538 {\scriptsize[+0.507, +0.570]} & 27.9 (0.34$\times$) & 80 \\
\rowcolor{oursbg} \method{} & 3.097 & +0.001 {\scriptsize[$-$0.008, +0.009]} & 37.6 (0.46$\times$) & 24 \\
\method{}, 4 loops & 3.095 & $-$0.001 {\scriptsize[$-$0.009, +0.007]} & 49.0 (0.60$\times$) & 24 \\
\method{}, 2 loops & 3.116 & +0.020 {\scriptsize[+0.010, +0.029]} & 33.5 (0.41$\times$) & 24 \\
\method{}, 1 loop & 3.170 & +0.074 {\scriptsize[+0.064, +0.084]} & 25.8 (0.31$\times$) & 24 \\
\midrule
\multicolumn{5}{c}{\textit{4 tokens per step}} \\
\midrule
Default & 3.354 & -- & 22.2 (1.00$\times$) & 80 \\
Default, 4 loops & 3.399 & +0.046 {\scriptsize[+0.035, +0.056]} & 13.3 (0.60$\times$) & 48 \\
Default, 2 loops & 3.577 & +0.223 {\scriptsize[+0.202, +0.245]} & 8.9 (0.40$\times$) & 32 \\
Default, 1 loop & 3.949 & +0.595 {\scriptsize[+0.562, +0.628]} & 6.7 (0.30$\times$) & 24 \\
LoopMDM stopping & 3.369 & +0.015 {\scriptsize[+0.009, +0.022]} & 16.4 (0.74$\times$) & 80 \\
Last-loop cache & 3.384 & +0.031 {\scriptsize[+0.023, +0.038]} & 22.2 (1.00$\times$) & 24 \\
Last-loop cache, 1 loop & 8.543 & +5.189 {\scriptsize[+4.961, +5.416]} & 9.9 (0.45$\times$) & 24 \\
First+last cache & 3.370 & +0.016 {\scriptsize[+0.010, +0.022]} & 22.2 (1.00$\times$) & 32 \\
Carry all states & 3.977 & +0.623 {\scriptsize[+0.593, +0.655]} & 9.9 (0.45$\times$) & 80 \\
Carry states selectively & 3.958 & +0.605 {\scriptsize[+0.573, +0.637]} & 9.9 (0.45$\times$) & 80 \\
\rowcolor{oursbg} \method{} & 3.356 & +0.003 {\scriptsize[$-$0.009, +0.014]} & 12.6 (0.57$\times$) & 24 \\
\method{}, 4 loops & 3.356 & +0.002 {\scriptsize[$-$0.009, +0.013]} & 13.0 (0.59$\times$) & 24 \\
\method{}, 2 loops & 3.455 & +0.102 {\scriptsize[+0.085, +0.120]} & 9.5 (0.43$\times$) & 24 \\
\method{}, 1 loop & 3.646 & +0.292 {\scriptsize[+0.273, +0.312]} & 7.8 (0.35$\times$) & 24 \\
\bottomrule
\end{tabular}
}
  \caption{LDLM 1.3B on 60 WikiText-103 test articles (three seeds): per-token loss, paired difference to the default decoder, layers per token, and KV copies.}
  \label{tab:ldlm_full}
\end{table}

\subsection{ALoDLM Configuration}
\label{app:alodlm}

Table~\ref{tab:other} reports ALoDLM's macro accuracy, which gives equal weight to each of the four benchmarks, together with pooled differences, which give equal weight to each of the 2,483 questions. In token-by-token mode at 1.7B, for example, macro accuracy changes from 69.8\% to 69.1\%, while pooled accuracy changes from 74.18\% to 74.59\%, a paired difference of $+0.4$ points. Across the four settings, pooled differences range from $-0.9$ to $+0.5$ points, and every 95\% interval includes zero.

For ALoDLM, \method{} caches loops~1 and~2 and restarts states. The number of copies was chosen on 1,500 MATH training questions disjoint from MATH-500: there, caching loop~2 alone trails the default decoder by 3.7 points at 1.7B and 3.0 at 8B in token-by-token mode, whereas two copies do not ($+0.5$ and $+0.7$ points). On the test sets, caching loop~1 alone lowers pooled accuracy at 1.7B by 1.4 points in token-by-token mode and 3.0 in parallel mode, and carrying states lowers it by 7.9 to 9.7 points in token-by-token mode.

\subsection{Ablation Details}
\label{app:ablation}

\looseness=-1 Figure~\ref{fig:ablation} changes one part of \method{} at a time on Basil. We apply the same changes to LDLM and measure its per-token loss on 60 WikiText-103 test articles with four tokens per step. Restarting states at every step raises this loss by 0.60, running one loop at a block's first step by 2.58, and pre-warming the next block by 0.73.

\subsection{Sensitivity}
\label{app:sensitivity}

\begin{figure}[!t]
  \centering
  \includegraphics[width=\columnwidth]{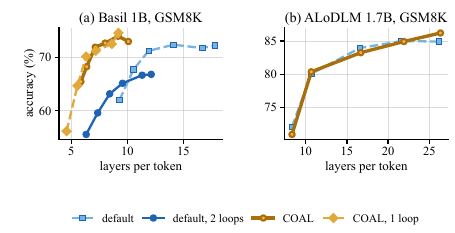}
  \caption{\looseness=-1 Accuracy against layers per token on GSM8K, one point per commit threshold.}
  \label{fig:frontier}
\end{figure}

\looseness=-1 Table~\ref{tab:grid} varies the numbers of \method{} on Basil's GSM8K questions, and Figure~\ref{fig:frontier} moves the commit threshold. Across the tested state-change thresholds from 0.1 to 0.3, with the other settings fixed, GSM8K accuracy ranges from 72.9\% to 73.4\% (Tables~\ref{tab:basil} and~\ref{tab:grid}), whereas the LoopMDM rule loses 1.9 and 4.9 points at 0.3 and 0.4. The loops at a block's first step and the loops of the refresh change accuracy by at most 1.2 points. As the commit threshold moves, \method{} traces a curve above the default decoder at every computation level on Basil and coincides with it on ALoDLM, whose layers per token it does not change.

\begin{table}[!t]
  \centering
  \footnotesize
  \setlength{\tabcolsep}{2.2pt}
  \resizebox{\columnwidth}{!}{\begin{tabular}{l|cc|cc}
\toprule
\textbf{Decoder (Basil, GSM8K)} & \textbf{Acc.} & \textbf{$\Delta$ (95\% CI)} & \textbf{Layers} & \textbf{KV} \\
\midrule
\method{}, $\epsilon=0.1$ & 73.1 & +0.6 {\scriptsize[$-$0.7, +1.9]} & 10.0 & 14 \\
\method{}, $\epsilon=0.15$ & 73.1 & +0.6 {\scriptsize[$-$0.7, +1.9]} & 8.7 & 14 \\
\method{}, $\epsilon=0.25$ & 73.1 & +0.6 {\scriptsize[$-$0.8, +1.9]} & 7.6 & 14 \\
\method{}, $\epsilon=0.3$ & 72.9 & +0.4 {\scriptsize[$-$1.0, +1.7]} & 7.5 & 14 \\
\method{}, surprisal, $\tau=0.2$ & 73.0 & +0.5 {\scriptsize[$-$0.8, +1.8]} & 9.1 & 14 \\
\method{}, surprisal, $\tau=1$ & 72.8 & +0.3 {\scriptsize[$-$1.0, +1.6]} & 7.4 & 14 \\
LoopMDM, $\epsilon=0.1$ & 72.3 & $-$0.2 {\scriptsize[$-$0.8, +0.4]} & 13.8 & 29 \\
LoopMDM, $\epsilon=0.15$ & 72.0 & $-$0.5 {\scriptsize[$-$1.4, +0.4]} & 13.4 & 29 \\
LoopMDM, $\epsilon=0.3$ & 70.6 & $-$1.9 {\scriptsize[$-$3.2, $-$0.6]} & 10.8 & 29 \\
LoopMDM, $\epsilon=0.4$ & 67.7 & $-$4.9 {\scriptsize[$-$6.5, $-$3.3]} & 10.1 & 29 \\
\method{}, 3 fixed loops & 73.0 & +0.5 {\scriptsize[$-$0.8, +1.8]} & 11.1 & 14 \\
\method{}, 4 fixed loops & 73.8 & +1.3 {\scriptsize[0.0, +2.7]} & 13.3 & 14 \\
\method{}, 2 loops at a block's first step & 72.3 & $-$0.3 {\scriptsize[$-$1.6, +1.1]} & 7.7 & 14 \\
\method{}, 8 loops at a block's first step & 73.3 & +0.8 {\scriptsize[$-$0.5, +2.1]} & 8.6 & 14 \\
\method{}, refresh with 2 loops & 72.3 & $-$0.2 {\scriptsize[$-$1.5, +1.2]} & 8.1 & 14 \\
\method{}, refresh with 8 loops & 73.7 & +1.2 {\scriptsize[$-$0.2, +2.5]} & 7.7 & 14 \\
\bottomrule
\end{tabular}
}
  \caption{\looseness=-1 Sensitivity on Basil 1B (GSM8K, three seeds): accuracy, paired difference to the default decoder, layers per token, and KV copies when one number of the decoder changes.}
  \label{tab:grid}
\end{table}

\subsection{Caches of Non-Looped Diffusion Models}
\label{app:ported}

\looseness=-1 Table~\ref{tab:ported} applies two caching schemes of non-looped diffusion models to Basil. With the default decoder, writing a token and caching it at once, as block diffusion does, loses 7.3 points, and updating written tokens for one or two more steps before freezing them, as dKV-Cache does, loses 1.4 and 1.0 points. We also combine both schemes with a fixed one-loop \method{} variant, which lets us compare freezing schedules without frozen tokens joining block-wide loops; this variant scores 39.2\%, 43.2\%, and 46.2\% when tokens are frozen immediately, one step later, and two steps later.

\begin{table}[!t]
  \centering
  \footnotesize
  \setlength{\tabcolsep}{2.2pt}
  \resizebox{\columnwidth}{!}{\begin{tabular}{l|cc|cc}
\toprule
\textbf{Decoder (Basil)} & \textbf{Acc.} & \textbf{$\Delta$ (95\% CI)} & \textbf{Layers} & \textbf{KV} \\
\midrule
Default, cache at once & 41.3 & $-$7.3 {\scriptsize[$-$8.5, $-$6.2]} & 20.0 & 29 \\
Default, freeze after 1 step & 47.4 & $-$1.4 {\scriptsize[$-$2.4, $-$0.4]} & 16.6 & 29 \\
Default, freeze after 2 steps & 48.3 & $-$1.0 {\scriptsize[$-$1.9, $-$0.1]} & 16.5 & 29 \\
\method{} (1 loop), cache at once & 39.2 & $-$9.2 {\scriptsize[$-$10.5, $-$8.0]} & 10.4 & 14 \\
\method{} (1 loop), freeze after 1 step & 43.2 & $-$5.6 {\scriptsize[$-$6.8, $-$4.5]} & 8.5 & 14 \\
\method{} (1 loop), freeze after 2 steps & 46.2 & $-$3.1 {\scriptsize[$-$4.2, $-$2.1]} & 8.4 & 14 \\
\bottomrule
\end{tabular}
}
  \caption{Accuracy, sequential layers per token, and KV copies per token for three cache-freezing schedules applied to the default decoder and to one-loop \method{} on Basil 1B (four test sets, three seeds). Acc.\ is macro accuracy over the four test sets; $\Delta$ is the pooled paired difference to the default decoder.}
  \label{tab:ported}
\end{table}

\begin{figure*}[!t]
  \centering
  \includegraphics[width=\textwidth]{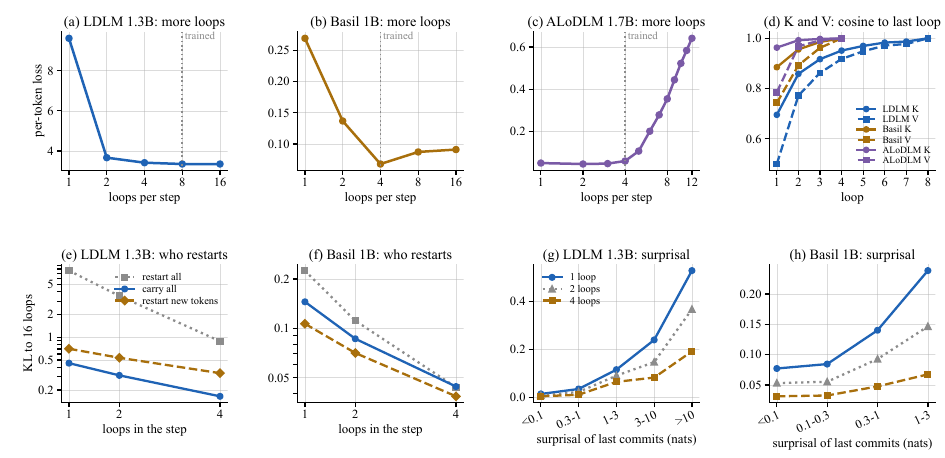}
  \caption{\textbf{(a--c)} The default decoder with more or fewer loops per step; the dotted line marks the number used in training. \textbf{(d)} Cosine similarity between the keys (K) and values (V) of each loop and those of the last loop. \textbf{(e, f)} KL divergence between the predictions at open positions after a few loops and after 16 loops, when a step restarts all states, carries all of them, or restarts only the tokens just written. \textbf{(g, h)} The same divergence for steps grouped by the surprisal of the tokens committed in the previous step.}
  \label{fig:mech_full}
\end{figure*}

\subsection{Probes on Held-Out Models}
\label{app:probes}

On Basil 1B-TSD, the probes selected restarting just-written tokens, which was better than continuing them by 1.7 GSM8K points and by 0.133 in loss. On the pretrained LDLM, they selected continuing them, which lowered the loss by 0.091 with one token per step and by 0.298 with four. On ALoDLM 8B, they selected the loop-2 cache over the last-loop cache, a difference of $+0.6$ points. Tables~\ref{tab:tsd} and~\ref{tab:ldlm0} give all decoders on the two block-wise held-out models: \method{} is comparable to or better than the default decoder on both while computing 0.58 times its layers on Basil 1B-TSD and 0.46 to 0.57 times on the pretrained LDLM, with one and four tokens per step. On Basil 1B-TSD, \method{} improves accuracy over the default decoder by 2.3 points on GSM8K and 1.8 points on MATH-500 while reducing sequential layers per token by approximately 42\% (Table~\ref{tab:tsd}).

\begin{table}[!t]
  \centering
  \footnotesize
  \setlength{\tabcolsep}{2.4pt}
  \resizebox{\columnwidth}{!}{\begin{tabular}{l|cc|c}
\toprule
\textbf{Decoder} & \textbf{Acc.} & \textbf{$\Delta$ (95\% CI)} & \textbf{Layers} \\
\midrule
\multicolumn{4}{c}{\textit{Basil 1B-TSD, GSM8K}} \\
\midrule
Default & 70.2 & -- & 11.8 \\
Default, 1 loop & 48.2 & $-$22.0 {\scriptsize[$-$24.8, $-$19.3]} & 6.7 \\
LoopMDM stopping & 71.6 & +1.4 {\scriptsize[$-$0.4, +3.2]} & 10.4 \\
Last-loop cache & 72.5 & +2.3 {\scriptsize[+0.2, +4.2]} & 11.3 \\
\rowcolor{oursbg} \method{} & 72.5 & +2.3 {\scriptsize[+0.2, +4.5]} & 6.8 \\
\method{}, 2 loops & 73.9 & +3.7 {\scriptsize[+1.6, +5.8]} & 7.5 \\
\method{}, 1 loop & 70.4 & +0.2 {\scriptsize[$-$2.0, +2.5]} & 6.2 \\
\method{}, keep new tokens' states & 70.8 & +0.6 {\scriptsize[$-$1.6, +2.8]} & 7.2 \\
\midrule
\multicolumn{4}{c}{\textit{Basil 1B-TSD, MATH-500}} \\
\midrule
Default & 45.0 & -- & 12.3 \\
Default, 1 loop & 28.6 & $-$16.4 {\scriptsize[$-$20.6, $-$12.2]} & 6.7 \\
LoopMDM stopping & 44.4 & $-$0.6 {\scriptsize[$-$4.0, +2.8]} & 10.6 \\
Last-loop cache & 48.6 & +3.6 {\scriptsize[$-$0.4, +7.6]} & 12.3 \\
\rowcolor{oursbg} \method{} & 46.8 & +1.8 {\scriptsize[$-$2.4, +6.0]} & 7.2 \\
\method{}, 2 loops & 46.8 & +1.8 {\scriptsize[$-$2.2, +5.8]} & 8.0 \\
\method{}, 1 loop & 44.8 & $-$0.2 {\scriptsize[$-$4.4, +4.0]} & 6.5 \\
\method{}, keep new tokens' states & 44.8 & $-$0.2 {\scriptsize[$-$4.4, +4.0]} & 7.7 \\
\bottomrule
\end{tabular}
}
  \caption{Held-out model Basil 1B-TSD: accuracy, paired difference to the default decoder, and layers per token.}
  \label{tab:tsd}
\end{table}

\begin{table}[!t]
  \centering
  \footnotesize
  \setlength{\tabcolsep}{2.4pt}
  \resizebox{\columnwidth}{!}{\begin{tabular}{l|cc|c}
\toprule
\textbf{Decoder} & \textbf{Loss} & \textbf{$\Delta$ (95\% CI)} & \textbf{Layers} \\
\midrule
\multicolumn{4}{c}{\textit{pretrained LDLM, 1 token per step}} \\
\midrule
Default & 3.073 & -- & 82.2 \\
Default, 1 loop & 3.836 & +0.762 {\scriptsize[+0.687, +0.848]} & 24.7 \\
LoopMDM stopping & 3.090 & +0.017 {\scriptsize[+0.009, +0.024]} & 60.3 \\
Last-loop cache & 3.152 & +0.078 {\scriptsize[+0.062, +0.095]} & 82.2 \\
\rowcolor{oursbg} \method{} & 3.071 & $-$0.003 {\scriptsize[$-$0.016, +0.011]} & 37.6 \\
\method{}, 4 loops & 3.072 & $-$0.002 {\scriptsize[$-$0.015, +0.012]} & 49.0 \\
\method{}, 2 loops & 3.091 & +0.017 {\scriptsize[+0.003, +0.031]} & 33.5 \\
\method{}, 1 loop & 3.147 & +0.074 {\scriptsize[+0.058, +0.090]} & 25.8 \\
\method{}, restart new tokens & 3.161 & +0.088 {\scriptsize[+0.068, +0.110]} & 38.0 \\
\midrule
\multicolumn{4}{c}{\textit{pretrained LDLM, 4 tokens per step}} \\
\midrule
Default & 3.322 & -- & 22.2 \\
Default, 1 loop & 4.142 & +0.820 {\scriptsize[+0.718, +0.938]} & 6.7 \\
LoopMDM stopping & 3.348 & +0.026 {\scriptsize[+0.018, +0.034]} & 16.7 \\
Last-loop cache & 3.404 & +0.082 {\scriptsize[+0.066, +0.098]} & 22.2 \\
\rowcolor{oursbg} \method{} & 3.334 & +0.012 {\scriptsize[$-$0.004, +0.027]} & 12.6 \\
\method{}, 4 loops & 3.331 & +0.009 {\scriptsize[$-$0.006, +0.024]} & 13.0 \\
\method{}, 2 loops & 3.440 & +0.117 {\scriptsize[+0.101, +0.133]} & 9.5 \\
\method{}, 1 loop & 3.652 & +0.329 {\scriptsize[+0.304, +0.355]} & 7.8 \\
\method{}, restart new tokens & 3.632 & +0.309 {\scriptsize[+0.275, +0.347]} & 12.7 \\
\bottomrule
\end{tabular}
}
  \caption{Held-out model: the pretrained LDLM 1.3B on 60 WikiText-103 test articles.}
  \label{tab:ldlm0}
\end{table}

\subsection{Speed and Memory}
\label{app:speed}

\begin{figure}[!t]
  \centering
  \includegraphics[width=\columnwidth]{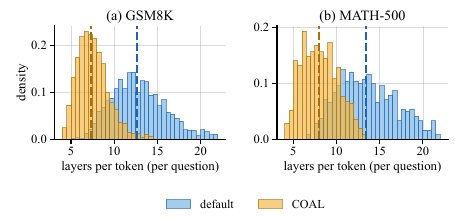}
  \caption{Basil 1B, seed 0: distribution of layers per token over the questions of two test sets; dashed lines mark the medians.}
  \label{fig:layers_hist}
\end{figure}

On Basil, the time per denoising step is 0.65, 0.64, 0.56, and 0.73 times the default at batch sizes 1, 8, 64, and 256 (Figure~\ref{fig:speed}b); unlike throughput, it does not depend on the longest answer in a batch. For LDLM, we use layers per token on WikiText-103 as the primary measure of decoding work, because the frequency of additional loops depends on the input distribution and is lower on GSM8K than on natural text. Figure~\ref{fig:layers_hist} shows how computation varies across questions on Basil: \method{} moves the whole distribution of layers per token to the left, and the median question needs 7 to 8 layers per token instead of 12 to 13.

\subsection{Full Mechanism Measurements}
\label{app:mechanism}

Figure~\ref{fig:mech_full} collects the measurements behind \S\ref{sec:motivation}. More loops than in training do not hurt LDLM and Basil much, but ALoDLM degrades quickly beyond four loops (a--c), so only the first two models can carry states for many steps. Keys converge to the last loop faster than values (d), and ALoDLM's keys and values are close to their final values after one loop. Carrying all states is best for LDLM and restarting the tokens just written is best for Basil (e, f), which is the choice the second probe makes. On both models, steps after surprising commitments are farther from convergence, and four loops close more of the gap than one (g, h).

\subsection{Question-Level Outcome Changes}
\label{app:flips}

For each test set, we pair the outcomes of the default decoder (D) and \method{} (C) question by question; for Basil, we pair the runs with the same seed and pool the three seeds. Let $b$ and $c$ be the numbers of questions solved only by D and only by C. If both decoders are equally accurate, each of the $b+c$ discordant questions is equally likely to fall on either side, so $b \sim \mathrm{Bin}(b+c, \tfrac{1}{2})$, and the exact McNemar test gives
\begin{equation}
  p = \min\Bigl(1,\; 2\sum_{i=0}^{\min(b,c)} \binom{b+c}{i}\, 2^{-(b+c)}\Bigr).
  \label{eq:mcnemar}
\end{equation}
\looseness=-1 We use question-level bootstrap confidence intervals for the main comparisons. As a reference for how many outcomes change without any change of decoder, we measure how often two seeds of the default decoder disagree, averaged over the three pairs of seeds:
\begin{equation}
  \frac{1}{3}\sum_{s<s'} \frac{1}{N}\sum_{q=1}^{N} \mathbf{1}\bigl[o_s(q) \ne o_{s'}(q)\bigr],
\end{equation}
where $o_s(q)$ is 1 if the decoder solves question $q$ with seed $s$ and 0 otherwise.

On Basil, correctness changes on 14.2\% to 20.7\% of question--seed pairs across benchmarks, compared with 14.1\% to 20.5\% disagreement between default-decoder seeds. The changes run in both directions and no test set gives $p<0.05$, so \method{} moves individual answers about as much as a new draw of the initial states does. ALoDLM decodes deterministically; the fraction of questions whose correctness changes ranges from 2.1\% to 12.8\% in token-by-token mode and from 2.8\% to 19.0\% in parallel mode, and after a Bonferroni correction across the 16 ALoDLM comparisons none gives $p<0.05$.

\subsection{Loss Along Long Outputs}
\label{app:blocks}

\begin{table}[!t]
  \centering
  \small
  \setlength{\tabcolsep}{4pt}
  \resizebox{\columnwidth}{!}{\begin{tabular}{l|cccc|c}
\toprule
\textbf{Decoder} & \textbf{Q1} & \textbf{Q2} & \textbf{Q3} & \textbf{Q4} & \textbf{slope} \\
\midrule
\multicolumn{6}{c}{\textit{LDLM 1.3B, WikiText-103 (56 blocks)}} \\
\midrule
Default, 2 loops & +0.215 & +0.195 & +0.226 & +0.245 & +0.0077 \\
Last-loop cache & +0.034 & +0.046 & +0.050 & +0.037 & +0.0008 \\
\rowcolor{oursbg} \method{} & $-$0.002 & $-$0.023 & $-$0.022 & $-$0.013 & $-$0.0020 \\
\method{}, 2 loops & +0.077 & +0.066 & +0.071 & +0.072 & $-$0.0008 \\
\method{}, 1 loop & +0.287 & +0.251 & +0.279 & +0.285 & +0.0013 \\
\midrule
\multicolumn{6}{c}{\textit{Basil 1B, MATH-500 fixed answers (63 blocks)}} \\
\midrule
Default, 2 loops & +0.076 & +0.065 & +0.070 & +0.065 & $-$0.0012 \\
Last-loop cache & +0.017 & +0.015 & +0.020 & +0.024 & +0.0016 \\
\rowcolor{oursbg} \method{} & +0.058 & +0.048 & +0.058 & +0.048 & $-$0.0013 \\
\method{}, 2 loops & +0.051 & +0.042 & +0.046 & +0.038 & $-$0.0020 \\
\method{}, 1 loop & +0.106 & +0.081 & +0.072 & +0.067 & $-$0.0081 \\
\bottomrule
\end{tabular}
}
  \caption{Loss difference to the default decoder (nats per token) along long outputs: means over the four quarters of the blocks (Q1 to Q4) and the least-squares slope per ten blocks (Eq.~\ref{eq:slope}).}
  \label{tab:blocks}
\end{table}

Table~\ref{tab:blocks} gives the numbers behind Figure~\ref{fig:length}. For each decoder, $d_k$ is its per-token loss minus that of the default decoder on block $k$, over the blocks with at least 640 scored tokens. Q1 to Q4 average $d_k$ over consecutive quarters of these blocks, and the slope is the least-squares fit
\begin{equation}
  \hat{\beta} = \frac{\sum_k (k-\bar{k})(d_k-\bar{d})}{\sum_k (k-\bar{k})^2},
  \label{eq:slope}
\end{equation}
\looseness=-1 reported per ten blocks. If errors compounded through the single cache, $d_k$ would grow with $k$ and $\hat{\beta}$ would be positive. For \method{}, the slope is slightly negative on both models ($-0.0020$ on LDLM and $-0.0013$ on Basil). The largest positive slope, $+0.0077$ for the default decoder with two loops on LDLM, adds about 0.04 over 56 blocks, a fifth of that decoder's mean difference. Every decoder keeps its rank in all four quarters. On Basil, we use fixed answers generated by the default decoder to measure how the loss difference evolves with output length; this evaluation characterizes the stability of the gap on those reference sequences.

\section{Extended Related Work}
\label{app:related}

\paragraph{Diffusion language models.}
Masked diffusion models generate text by unmasking tokens over a number of denoising steps. MDLM trains them with a weighted sum of masked language modeling losses \citep{sahoo2024mdlm}, SEDD estimates ratios of the data distribution \citep{lou2024sedd}, and LLaDA scales masked diffusion to 8B parameters \citep{nie2025llada}. Block diffusion decodes left to right over blocks and by diffusion within a block \citep{arriola2025block}, so finished blocks can be cached as in an autoregressive model; Basil, LDLM, and ALoDLM all decode in this block-wise or windowed fashion. Every denoising step of these models runs the full network over the open positions, which is the cost that looping multiplies.

\paragraph{Looped and recurrent-depth models.}
Universal Transformers apply one block of layers repeatedly and halt each position separately with adaptive computation time \citep{dehghani2019universal,graves2016act}. Recurrent-depth models such as Huginn iterate a shared block many times to spend more computation at test time, and allow a different number of iterations per token \citep{geiping2025huginn}; their parallel samplers relate this iteration to the denoising steps of diffusion models \citep{geiping2025samplers}. Looped diffusion models combine both iterations: LoopMDM stops looping when states change little \citep{lee2026loopmdm}, ALoDLM loops adaptively within a sliding window \citep{fang2026alodlm}, and Don't Restart the Loop and fixed-point masked generative modeling carry loop states across steps \citep{angelis2026restart,miele2026cofre}. \method{} adds a single cache to carried states and shows when the tokens just written must restart instead of carrying their states.

\paragraph{Adaptive computation.}
Adaptive computation time adds a halting unit and a penalty on the number of steps \citep{graves2016act}, and CALM exits early per token with a confidence threshold calibrated to keep the output consistent with the full model \citep{schuster2022calm}. Both are trained or calibrated for one model. \method{} uses quantities already available during decoding and requires no additional training; we select the stopping signal and its threshold on development data (Appendix~\ref{app:details}). Its state-change rule thresholds the change between loops, as LoopMDM does within a step, and its surprisal rule uses a quantity that diffusion decoding already computes, the probability of the token just committed. Proposition~\ref{prop:surprisal} bounds the change that a commitment causes at the open positions by its surprisal, and Proposition~\ref{prop:total} bounds the total change over a block.

\paragraph{Caches in looped autoregressive models.}
Continuous Depth Batching keeps an extra first-loop copy for models whose single copy fails \citep{schwethelm2026cdb}; SinkLoop aligns shallow prefill keys and values to deep ones \citep{zhang2026sinkloop}; the parallel samplers of \citet{geiping2025samplers} keep the latest keys and values and freeze those that change little; FlashLoop updates only the tokens whose states change most and stores later loops as residuals \citep{yang2026flashloop}; and BeNice trains the loops to share keys and values \citep{prairie2026benice}. Loop Behind and Late Entry let the token being written run fewer loops and read the caches of deeper loops \citep{gong2026loopbehind,jin2026late}. LoopKV, LoopVQ, and Looped Latent Attention compress or quantize the per-loop caches \citep{zhou2026loopkv,cheong2026loopvq,oneill2026lla}, which is complementary to storing fewer copies. In all of these models, a token is computed once and never revisited, so a token reading a deep cache is always cold; in a diffusion model, most tokens are revisited at the next step, and carrying their states makes them warm (Proposition~\ref{prop:warmdeep}).

\paragraph{Caches in diffusion language models.}
\looseness=-1 Fast-dLLM caches the keys and values of finished blocks and of the blocks after the current one, and decodes several confident tokens per step \citep{wu2025fastdllm}; dKV-Cache delays caching a decoded token, because its representation still changes right after decoding \citep{ma2025dkv}; D2F starts decoding the next block before the current one is finished \citep{wang2025d2f}; and EntropyCache recomputes the cache when decoded tokens have high entropy \citep{cheong2026entropycache}. EntropyCache uses token entropy to decide when to refresh cached representations, whereas \method{} uses the surprisal of newly committed tokens to allocate loops at the next denoising step. All of these methods assume one network pass per step. The two schemes that fit Basil's decoder, caching a token when written or a few steps later, lose 1.0 to 7.3 points with the default decoder (Appendix~\ref{app:ported}).

\paragraph{Serving.}
Paged memory management lets a server batch more requests when each one stores less \citep{kwon2023vllm}. Because \method{} reduces the KV copies of every model, from 29 to 14 per token on Basil and by 50\% and 38\% on the two ALoDLM models, it raises the number of requests that fit on one GPU: in parallel mode, ALoDLM 1.7B answers 256 questions at once with \method{} but not with the default decoder (\S\ref{sec:results}).

\end{document}